\documentclass{article}

\usepackage{iclr2027_conference,times}
\iclrfinalcopy

\usepackage{latexsym}
\usepackage[T1]{fontenc}
\usepackage[utf8]{inputenc}
\usepackage{microtype}
\usepackage{graphicx}
\RequirePackage{xurl}

\usepackage{url}
\usepackage{booktabs}
\usepackage{amsfonts}
\usepackage{nicefrac}
\usepackage{xcolor}
\usepackage{tabularx}
\usepackage{array}
\usepackage{tikz}
\usepackage{amsmath}
\usepackage{amssymb}
\usepackage{enumitem}
\usepackage{xspace}
\usepackage{multirow}
\usepackage{caption}
\usepackage{hyperref}
\usepackage{longtable}
\usepackage{placeins}
\usepackage{float}
\usepackage{listings}
\usepackage{adjustbox}

\usepackage[nameinlink,capitalize]{cleveref}
\crefname{section}{Sec.}{Secs.}
\Crefname{section}{Section}{Sections}
\crefname{table}{Tab.}{Tabs.}
\Crefname{table}{Table}{Tables}
\crefname{appendix}{App.}{Apps.}
\Crefname{appendix}{Appendix}{Appendices}

\usetikzlibrary{arrows.meta,fit}

\newcommand{\joonki}[1]{{\color{black}#1}}
\newcommand{\red}[1]{{\color{black}#1}}

\definecolor{revisionblue}{RGB}{0,70,140}
\DeclareRobustCommand{\rev}[1]{{\color{black}#1}}

\newcommand{\jinbae}[1]{{\color{black}#1}}

\title{Evaluating Any-to-Any Instruction Following \\ with Omni-modal Instruction}

\author{
Joonki Min$^{1,*}$ \quad
Hyungwook Choi$^{1}$ \quad
Jinbae Im$^{2,3,\dagger}$ \quad
Joonseok Lee$^{1,4,\dagger}$ \\
$^{1}$Seoul National University \quad
$^{2}$NAVER Cloud AI \quad
$^{3}$KAIST \quad
$^{4}$Hanwha Aerospace \\
\texttt{\{minc69,chooi221,joonseok\}@snu.ac.kr},
\texttt{jinbae.im@navercorp.com}
}

\begin{document}
\maketitle

\begingroup
\renewcommand{\thefootnote}{\fnsymbol{footnote}}
\footnotetext[1]{Work conducted as part of an internship at NAVER Cloud AI.}
\footnotetext[2]{Corresponding authors.}
\endgroup

\par
\noindent
\begin{minipage}{\linewidth}
    \centering
    \includegraphics[width=\linewidth]
{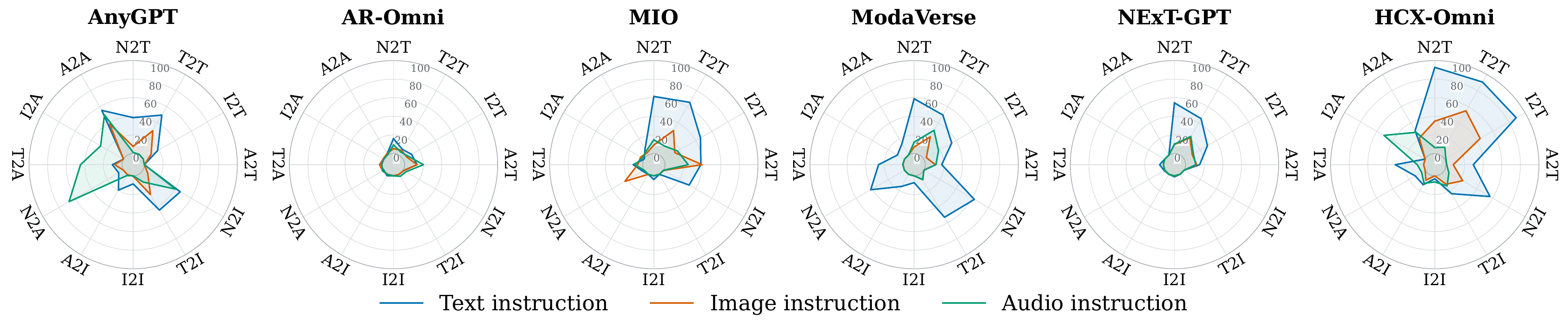}
    \captionof{figure}{%
        \textbf{Any-to-any models follow instructions poorly, and worse when the instruction is not text.} End-to-end instruction following score per context-to-output task (N/T/I/A: none/text/image/audio), with the instruction given as text, image, or audio. \textsc{Omni-Instruct} measures instruction following across any-to-any tasks and instruction modalities.
    }
    \label{fig:teaser}
\end{minipage}
\par

\begin{abstract}
Any-to-any models are expected to follow user instructions and respond in multiple modalities. In this setting, instruction following is not limited to satisfying content or format constraints, but also requires understanding how the instruction is conveyed. To extensively assess this capability of any-to-any systems, we introduce a novel benchmark, \textsc{Omni-Instruct}, which evaluates instruction following in any-to-any models with various context, instruction, and output modalities across text, image, and audio. Using our proposed framework, we extensively evaluate recent any-to-any models, decoupling output-modality routing from instruction compliance. From our study, we discover that 1) routing failure is the dominant factor for most apparent performance drops, 2) even when correctly routed, models show distinct compliance failure patterns, and 3) models remain vulnerable to omnimodal instructions, struggling to understand and follow requests conveyed through images or speech. The benchmark is available at \url{https://huggingface.co/datasets/joon0822/omni-instruct}.
\end{abstract}

\section{Introduction}
\label{intro}

Real-world communication is inherently omnimodal;
we speak, write a message, show an image, listen to audio, and often expect responses in different forms depending on the situation.
This has motivated the development of any-to-any models~\citep{lu2024unifiedio2,wang2025mio,wu2024nextgpt,gong2025mingomni,tang2023codi} that aim to process inputs across text, image, and audio and produce outputs such as text, speech, images, or combinations of them.
As these models operate beyond text-only interactions, their evaluation should also focus on measuring their capability to produce high-quality artifacts across multiple modalities.

Beyond artifact quality, however, a more basic capability must also be assessed: instruction following, which refers to meeting the requirements a user explicitly states~\citep{NEURIPS2022_b1efde53,zhou2023ifeval}.
For any-to-any models, instruction following becomes considerably more challenging than in conventional LLMs, since the model needs to precisely understand what the user intends across inputs that may span text, image, and audio and then deliver the response in the modality the user specifies.
On the input side, the model should be able to distinguish the instruction from the context, which may itself be an image or audio, since instructions may not always be conveyed in text.
They may be spoken in audio or embedded in an image in a form such as handwritten text.
In practice, image editors already accept markup drawn on the image~\citep{adobe2026markup,google2025geminidrop} and spoken editing requests~\citep{adobe2026assistant}, and questions may be posed as screenshots or photos~\citep{yue-etal-2025-mmmu}.
On the output side, if a user asks for a visual notice but the model returns a textual description, the response may be informative, but the model has still failed to perform the requested action.
Such failures unnecessarily waste the user's time and effort in reformulating and repeating the request, as well as generation tokens spent on unused artifacts.
Moreover, the output modality cannot always be fixed in advance; screenless devices, for example, offer no output selector.

However, a systematic evaluation of instruction following capability in any-to-any models has been largely underexplored.
Conventional benchmarks~\citep{zhou2023ifeval,jiang2024followbench,qin2024infobench,qian2024miabench,ding2025mmifengine} typically assume a fixed input and response modality, focusing only on whether a model satisfies textual, structural, and perception-grounded constraints.
Yet, as shown in~\cref{fig:teaser}, existing any-to-any models exhibit substantial variation in instruction following capabilities across diverse input-output modality settings.
They even respond very differently depending on the instruction modality alone; for example, simply switching a text instruction to an image or speech form substantially shifts the performance.

\begin{figure}[t]
    \vspace{-0.1cm}
    \centering
    \includegraphics[width=\textwidth]{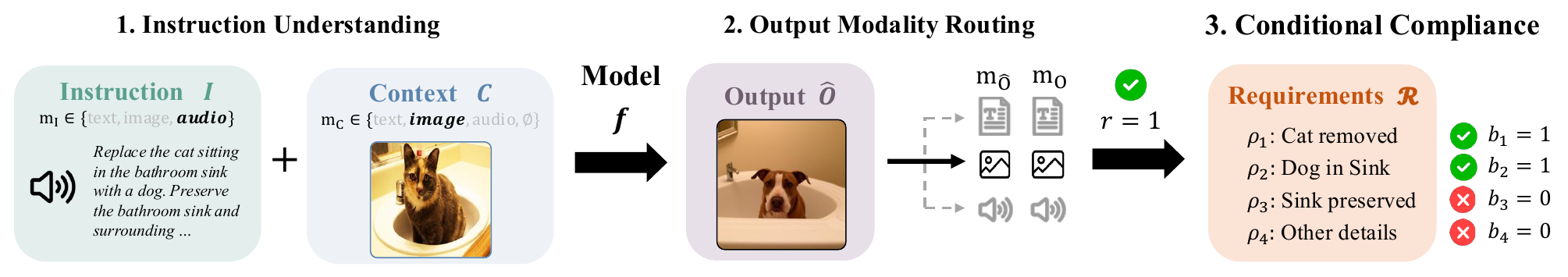}
    \vspace{-0.6cm}
    \caption{\textbf{Overview of \textsc{Omni-Instruct}.} A model receives an instruction $I$ and a context $C$ in any modality, must route its output to the requested modality, and, only if routed correctly, is scored on binary requirements $\rho$.}
    \label{fig:overview}
    \vspace{-0.8cm}
    \label{fig:omni-instruct}
\end{figure}

To bridge this gap, we
introduce \textsc{Omni-Instruct}, an any-to-any instruction following benchmark with omnimodal instruction, designed to evaluate this missing capability.
We first decompose any-to-any instruction following into the three capabilities shown in \cref{fig:omni-instruct}: understanding the instruction from the given input, producing the output in the requested modality, and satisfying the fine-grained requirements in the instruction.
In this benchmark, we independently vary the modality of the instruction, the context, and the requested output.
This design allows us to test if a model can infer the intended output from realistic user instructions rather than only from an explicit text instruction.

For a clearer understanding of where a model fails, we separately evaluate the following two capabilities.
First, we assess if the model routes to the requested output modality (\emph{output-modality routing}).
Then, conditioned on the produced output, we evaluate if the generated artifact satisfies the instruction with modality-specific requirements (\emph{conditional compliance}).
This separation is crucial, since a model can produce high-quality content in the wrong modality, or route to the correct modality without satisfying %
detailed constraints in the returned content. %
By separating these two,
our \textsc{Omni-Instruct} systematically exposes failure modes %
\joonki{of} 
aggregated output-quality evaluation. %

We conduct a comparative study on
a variety of current any-to-any models, revealing several failure patterns.
We discover that in fact many models fail at the early modality routing stage by falling back to text or omitting the requested modality.
We also find that the modality used in the instruction itself significantly affects the performance; 
\emph{e.g.}, replacing a text instruction with speech or image 
substantially degrades both routing accuracy and downstream compliance, even when the semantic request is unchanged.
These results suggest that current any-to-any models remain far from robust instruction followers under any-to-any settings.

Our contributions are summarized as follows:
\begin{itemize}[leftmargin=2em, itemsep=0.1em, topsep=0em, parsep=0.1pt, partopsep=0pt]
    \item We formulate any-to-any instruction following as three sequential capabilities---omnimodal instruction understanding, output-modality routing, and conditional compliance---treating the requested output modality as an explicit requirement of the instruction.

    \item We introduce \textsc{Omni-Instruct}, which independently varies instruction, context, and output modalities across diverse tasks and delivers the same request through text, image, and audio with its context, output target, and rubric held fixed, together with routing-aware metrics (RA, CC, E2E) that separate failures to deliver the requested modality from failures to satisfy its requirements.

    \item Leveraging our benchmark, we systematically diagnose current any-to-any models beyond aggregate scores, tracing where along the instruction following process their failures arise and highlighting directions for improvement.

\end{itemize}

\section{Related Work}
\label{sec:related}

\noindent
\textbf{Instruction Following Benchmarks.}
Text-only instruction following benchmarks \citep{zhou2023ifeval, jiang2024followbench, qin2024infobench, wen2024complexbench} 
study verifiable, fine-grained, or decomposed constraints, including content, format, length, style, and structural requirements.
They have established instruction following as a distinct evaluation target from general response quality, requiring the response not just to be fluent and useful but also to satisfy the explicitly given user constraints.

Extending to multimodal contexts,
LLaVA-Bench \citep{liu2023llava} and VisIT-Bench \citep{bitton2023visitbench} evaluate instruction following for image-conditioned visual assistants, while MM-Vet \citep{yu2023mmvet} evaluates integrated vision-language capabilities with open-ended responses.
More directly, MIA-Bench \citep{qian2024miabench} evaluates complex instruction adherence over image-prompt pairs, and MM-IFEval \citep{ding2025mmifengine} evaluates compose-level output constraints and perception-level constraints tied to image inputs. 
These benchmarks use multimodal contexts but retain textual instructions and a predetermined response channel.
\rev{VoiceBench~\citep{chen-etal-2026-voicebench} and SpeechInstructBench~\citep{wang-etal-2025-inserter} extend evaluation to spoken instructions, while focusing on textual response content.}

Our benchmark extends instruction following evaluation to \emph{any-to-any interactions}, as shown in~\cref{tab:benchmark-comparison}.
Following an instruction is not limited to satisfying constraints within a predetermined output channel; it also requires understanding the modality in which the instruction is given and selecting the output modality requested by the user.
For this, we formulate instruction-modality understanding and output-modality routing as core capabilities of omnimodal instruction following, and design our evaluation focusing on the cases that %
prior instruction following benchmarks largely leave unmeasured.

\begin{table}[t]
\centering
\scriptsize
\setlength{\tabcolsep}{8pt}
\renewcommand{\arraystretch}{1.0}
\caption{
\textbf{Comparison of instruction following benchmarks.}
Instruction and context distinguish instruction delivery from task source material.
Routing assesses requested output-modality fulfillment.}
\label{tab:benchmark-comparison}
\vspace{-0.2cm}
\begin{tabular}{
    @{\extracolsep{\fill}}lccccc@{}
}
\toprule
Benchmark
& \shortstack{Instruction}
& \shortstack{Context}
& \shortstack{Output}
& \shortstack{Modality routing} \\
\midrule

IFEval \citep{zhou2023ifeval}
& Text & Text & Text & $\times$ \\

FollowBench \citep{jiang2024followbench}
& Text & Text & Text & $\times$ \\

InFoBench \citep{qin2024infobench}
& Text & Text & Text & $\times$ \\

ComplexBench \citep{wen2024complexbench}
& Text & Text & Text & $\times$ \\

VisIT-Bench \citep{bitton2023visitbench}
& Text & Image & Text & $\times$ \\

MIA-Bench \citep{qian2024miabench}
& Text & Image & Text & $\times$ \\

MM-IFEval \citep{ding2025mmifengine}
& Text & Image & Text & $\times$ \\

Speech-IFEval \citep{lu25c_interspeech}
& Text & Audio & Text & $\times$ \\

IFEval-Audio \citep{gao2025ifevalaudio}
& Text & Audio & Text & $\times$ \\

\midrule
\textbf{\textsc{Omni-Instruct} (Ours)}
& \textbf{Text/Image/Audio}
& \textbf{Text/Image/Audio}
& \textbf{Text/Image/Audio}
& $\circ$ \\

\bottomrule
\end{tabular}
\vspace{-0.4cm}

\end{table}

\textbf{Any-to-Any Models.}
Recent multimodal LLMs have evolved from vision-language models toward omnimodal models that can perceive and interact across text, image, and audio.
A first line of models \citep{xu2025qwen25omni,minicpmo2025,li2024baichuanomni,fu2024vita,liu2025ola,fang2024llamaomni} emphasizes omnimodal perception and interaction, typically producing text or speech responses from omnimodal inputs rather than arbitrary visual outputs.
Meanwhile, any-to-any models \citep{tang2023codi,wu2024nextgpt,lu2024unifiedio2,zhan2024anygpt,wang2024modaverse, wang2025mio,gong2025mingomni,li2025unimoeomni,hcx2026omni,cheng2026aromni} aim to produce non-text or interleaved multimodal outputs, including images, speech or audio, and mixed responses.

Recent evaluation efforts such as OmniBench \citep{li2024omnibench}, OmniEval \citep{zhang2025omnieval}, and Omni$\times$R \citep{chen2025omnixr} evaluate integrated understanding and reasoning over visual, auditory, and textual inputs, typically through text or QA-style outputs. %
More recently, benchmarks such as MixEval-X \citep{ni2024mixevalx}, TaskAnything \citep{pu2025judgeanything}, and UniM \citep{Li_2026_CVPR}
broaden evaluation toward any-to-any or all-modality tasks, assessing real-world task mixtures, interleaved multimodal generation, output quality, preference, or judge behavior. 
\rev{Align-Anything \citep{ji2024align} also covers all-modality understanding and generation, but uses textual questions and responses in multimodal understanding, and textual prompts without separately
supplied context in generation.}
Its modality selection is evaluated on a separate prompt set as agreement with human preference, rather than as delivery of a modality the user explicitly requested. %
In contrast to prior work, we formulate any-to-any interaction as a fine-grained instruction following problem, and extend this formulation to omnimodal instructions to evaluate whether models satisfy both the requested modality and task-specific constraints.

\section{Any-to-Any Instruction Following}
\label{sec:any_to_any_if}

For any-to-any interaction, a user specifies not only what to do but also in which modality the result should be delivered, and the request itself may arrive in various forms. 
Following such a request requires the model to distinguish the instruction from the context, deliver its response in the requested output modality, and satisfy the detailed requirements of the request.
We first define the components of any-to-any instruction following (\cref{sec:task_setting}), and describe its criteria and metrics (\cref{sec:elements}).

\subsection{Definition of Context, Instruction, and Output}
\label{sec:task_setting}
We distinguish two role-specific components of the model input: instruction and context.
The instruction $I$ specifies the requested operation, output form, and constraints, while the context $C$ provides the evidence, source content, or editable artifact needed to perform the task specified in the instruction.
This distinction is based on role, not modality; \emph{e.g.}, an image may provide visual evidence or carry a task instruction, while an audio clip can also serve as source speech or a spoken directive.
Given these inputs, a model $f$ produces a response output $\smash{\hat{O}}=f(I,C)$.

We denote the instruction, context, and requested output modalities by $m_I$, $m_C$, and $m_O$, respectively.
We use $m_I,m_O\in\mathcal{M}=\{\text{text},\text{image},\text{audio}\}$ and $m_C\in\mathcal{M}\cup\{\varnothing\}$, where $\varnothing$ denotes the absence of context.
Under the any-to-any setting, these axes can be arbitrarily combined; \emph{i.e.},
$(m_C,m_O)$ specifies a task family defined by modality, %
while $m_I$ specifies how the instruction is conveyed.

\subsection{Instruction Following Criteria and Metrics}
\label{sec:elements}

Given an instruction and an optional context, any-to-any instruction following requires producing a response that performs the requested operation and satisfies its constraints in the requested modality.
We decompose this process into three sequential elements: understanding the instruction, routing to the requested output modality, and complying with its detailed requirements.

\textbf{Instruction Understanding.}
The model first needs to clearly separate the instruction from the context.
That is, the instruction should be treated as a directive to execute, rather than as further material to describe, transcribe, or edit.
This is often not trivial, since $m_I$ and $m_C$ vary independently and the same modality can play either role; \emph{e.g.}, an image may be a picture to edit or a card stating how to edit, and a speech clip may be the utterance to transcribe or the spoken request itself.
Unless the context and instruction are clearly distinguished, a model may perform an unintended task, \emph{e.g.}, captioning an instruction image or transcribing a spoken directive.
Therefore, we vary $m_I$ to evaluate the robustness of omnimodal instruction following in any-to-any models.

\textbf{Output-modality Routing.}
The model then needs to infer the output modality requested by the instruction and deliver its response in that modality.
We call this \emph{output-modality routing}. Let $m_{\hat{O}}$ denote the output modality of the generated response $\smash{\hat{O}}$; 
we define the success of routing as an exact match between $m_{\hat{O}}$ and $m_O$:
\begin{equation}
    r = \mathbb{I}\!\left[
        \,m_{\hat{O}} = m_{O}\,
    \right],
    \label{eq:routing}
\end{equation}
where $\mathbb{I}$ is the indicator function. We consider the modality match as a necessary condition for a correct answer.
That is, if the answer is in a wrong modality, it is considered incorrect even if its content conveys correct information.

\textbf{Conditional Compliance.}
Routing is necessary but not sufficient.
Given a correctly routed response for an instance (denoted by $r=1$), the model should perform the requested operation and satisfy its instruction-specific requirements, including context grounding, semantic and structural constraints, and modality-specific constraints such as textual format, visual layout, or speech duration and style.
We denote these $K$ requirements by $\mathcal{R}=\{\rho_{j}\}_{j=1}^{K}$, where each $\rho_{j}$ specifies an atomic requirement.
Let a binary rubric score $b_{j}\in\{0,1\}$ indicate whether the model output $\smash{\hat{O}}$ satisfies $\rho_{j}$.
We define \emph{conditional compliance} $q$ as the fraction of satisfied requirements:
\begin{equation}
    q = \mathbb{I}[r = 1] \cdot \frac{1}{K}\sum_{j=1}^{K} b_{j}.
    \label{eq:compliance}
\end{equation}

\textbf{Metrics.}
Over $N$ test instances, we report the Routing Accuracy (RA), Conditional Compliance (CC), and End-to-end (E2E) scores:
\begin{equation}
    \mathrm{RA} = \frac{\sum_i r_i}{N}, \qquad
    \mathrm{CC} = \frac{\sum_i r_i q_i}{\sum_i r_i}, \qquad
    \mathrm{E2E} = \frac{\sum_i r_i q_i}{N}.
    \label{eq:metrics}
\end{equation}
RA measures how often the requested output modality is correctly delivered, while CC measures mean instruction compliance among correctly routed responses.
E2E evaluates instruction following over all requests, assigning zero credit to routing failures.
Together, these metrics distinguish failures to deliver the requested output form from failures to satisfy requirements within that form, while capturing their combined effect.

\section{The \textsc{Omni-Instruct} Benchmark}
\label{sec:method}

\begin{figure*}[t]
    \centering
    \includegraphics[width=\textwidth]{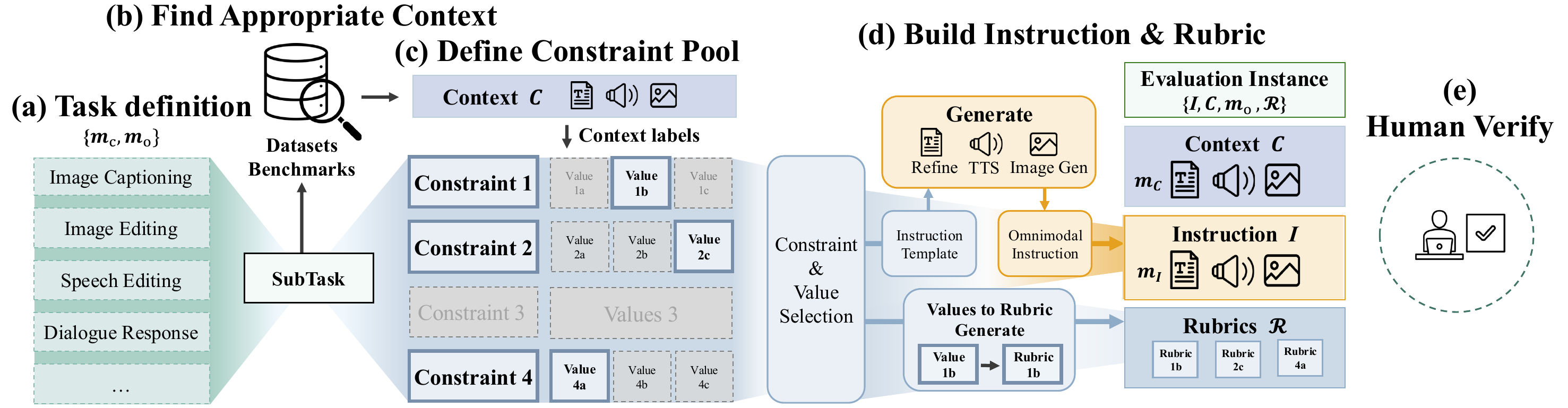}
    \caption{\textbf{Overview of our benchmark construction pipeline.}}
    \label{fig:overall-pipeline}
\end{figure*}

We present \textsc{Omni-Instruct}, a novel benchmark for any-to-any instruction following that instantiates the formulation in \cref{sec:any_to_any_if}.
As summarized in \cref{fig:overall-pipeline}, we (a) define task families, (b) curate source contexts, (c) specify constraint pools, (d) compose instructions and rubrics from sampled constraints, and (e) verify the instances through automatic screening and human review.
Each instance $\boldsymbol{x} = (I, C, m_{O}, \mathcal{R})$ consists of an instruction $I$ delivered in modality $m_{I}$, an optional context $C$, a requested output modality $m_O$, and a set of binary rubrics $\mathcal{R}$.
By construction, each rubric score $b_j$ corresponds to a requirement $\rho_j\in \mathcal{R}$ stated in the instruction or required by grounding in the context.

\noindent
\textbf{Task Definition.}
Following \cref{sec:task_setting}, 
we %
exhaustively cover the cross product of four input context conditions ($m_C$) and three output modalities ($m_O$), yielding 12 any-to-any scenarios, illustrated in \cref{fig:overall-pipeline}(a).
Each task family, specified by a pair of modalities, covers various kinds of subtasks.
For instance, the (image, text) family contains visual scene summarization, character recognition, and document or chart understanding, while the (audio, audio) family covers speech editing and spoken dialogue responses.
In total, we cover 25 such subtasks, whose full list is provided in
\cref{tab:benchmark-context-output-subtasks} in \cref{app:taxonomy-statistics}.

\noindent
\textbf{Context Sourcing.}
We map each subtask to existing datasets and benchmarks that address a similar task and draw context assets from them, as illustrated in \cref{fig:overall-pipeline}(b).
Specifically, we incorporate dialogue and table corpora for text contexts~\citep{gliwa-etal-2019-samsum,nan-etal-2022-fetaqa,parikh-etal-2020-totto}; natural images~\citep{lin2014microsoft,rosch-etal-2024-enhancing}, text-rich charts and documents~\citep{masry-etal-2022-chartqa,singh2019textvqa,mathew2021docvqa}, and image-editing pairs~\citep{zhang2023magicbrush} for image contexts; and read speech~\citep{panayotov2015librispeech} together with speech labeled for intent~\citep{gerz-etal-2021-multilingual} or emotion~\citep{zhou2021seen} for audio contexts.
The selection criteria for each source are twofold:
1) the asset must be meaningful for the target operation, and 2) it must carry labels, such as captions, transcripts, chart values, edit targets, or speaker and emotion labels, that can ground both the instruction and its judgment.
We retain these labels as hidden reference metadata for the judge.
Source splits and potential overlap with model training data are discussed in \cref{app:overlap}, with an evaluation on fresh material in \cref{app:fresh}.

\noindent
\textbf{Constraint Pools.}
For each subtask, we define the constraints an instruction may impose, and each constraint specifies the type of values it admits, as seen in \cref{fig:overall-pipeline}(c).
These value pools are context-dependent; given a concrete context, each constraint is instantiated with candidate values grounded in the context.
For image editing, for instance, the constraints specify which object to modify and how, which other content should be preserved, and whether the camera viewpoint should remain consistent.
Across output modalities, text outputs are constrained in format, length, and sentence or bullet count; image outputs in objects, counts, colors, rendered text, and layout; and audio outputs in transcript content, duration, speaker gender, and emotion.

\noindent
\textbf{Instruction and Rubric Generation.}
For each instance, we sample a context and a corresponding set of constraint-value pairs, composed as %
an instruction and rubrics in \cref{fig:overall-pipeline}(d).
From this, an instruction template is first generated for each subtask.
An LLM~\citep{openai2025gpt5} is then instructed to naturally rephrase the template without adding or removing constraints.
Finally, the instruction is delivered in three modalities: kept as text, rendered as an image by Gemini 3.1 Flash Image~\citep{deepmind2025gemini3flashimage} in note, card, or message style, or synthesized as speech using GPT-4o-mini TTS~\citep{hurst2024gpt}, mixed with mild real-world background noise~\citep{snyder2015musan}; we use \emph{speech instruction} and \emph{audio instruction} interchangeably. 

\noindent
\textbf{Human Verification.}
Every instance goes through a two-stage review.
An omnimodal judge first screens it for task coherence, instruction-context and instruction-rubric alignment, clarity, rubric judgeability, source suitability, and answer leakage.
Flagged instances, together with a sample of passed ones, are then %
reviewed and, where needed, revised by human annotators.
For image and audio instructions, automatic audits and human checks additionally verify that the carrier is legible and conveys exactly the refined instruction, without hints or added constraints.
The resulting benchmark contains 1,800 instances.
See \cref{app:detail-construction} for details.

\textbf{Evaluation Protocol.}
We evaluate each instance with the metrics defined in \cref{sec:elements}.
We first check whether a valid, decodable artifact of the requested type is returned.
A malformed or truncated media span is judged as absent. Routing succeeds only when every requested modality is delivered and no unrequested media is emitted.
Note that we permit accompanying text alongside a requested image or audio as an exception, since text serves as the default output for the majority of models; \cref{app:output-modality-matching} reports results when such text is disallowed.
For each correctly routed response ($r = 1$), an omnimodal judge, Gemini~3.5 Flash, takes the instruction, context, hidden reference metadata, response, and rubric, and assigns a binary rubric score $b_{j} \in \{0,1\}$ to each rubric item $\rho_j \in \mathcal{R}$.
These labels are aggregated into the compliance score $q$ according to \cref{eq:compliance}.
On a held-out calibration set, comparison with the human judge majority yields Cohen's $\kappa = 0.766$ for rubric labels and $\mathrm{ICC}(A,1) = 0.849$ for instance-level scores. %
Agreement is comparable on 120 outputs from image- and audio-delivered instructions ($\kappa = 0.791$, $\mathrm{ICC}(A,1) = 0.855$).
\cref{app:human-alignment,app:judge-model-ablation} provide further details on human-alignment results and ablations on judge models.

\begin{table*}[t]
\centering
\scriptsize
\setlength{\tabcolsep}{1.0pt}
\renewcommand{\arraystretch}{1.0}
\caption{\textbf{Instruction following performance across modality axes.}
Routing Accuracy (RA), Conditional Compliance (CC), and End-to-end (E2E) scores are on a 0--100 scale. Per column, \textbf{bold} and \underline{underlining} mark the best and second-best distinct scores across the six models.}
\label{tab:main}
\begin{tabular*}{\linewidth}{@{\extracolsep{\fill}}l*{15}{r}@{}}
\toprule
& \multicolumn{3}{c}{\textbf{Overall}} & \multicolumn{12}{c}{\textbf{Context modality}} \\
\cmidrule(lr){2-4}\cmidrule(lr){5-16}
& \multicolumn{3}{c}{All} & \multicolumn{3}{c}{None} & \multicolumn{3}{c}{Text} & \multicolumn{3}{c}{Image} & \multicolumn{3}{c}{Audio} \\
\cmidrule(lr){2-4}\cmidrule(lr){5-7}\cmidrule(lr){8-10}\cmidrule(lr){11-13}\cmidrule(lr){14-16}
Model & RA & CC & E2E & RA & CC & E2E & RA & CC & E2E & RA & CC & E2E & RA & CC & E2E \\
\midrule
AnyGPT & \underline{44.33} & \underline{42.04} & \underline{18.64} & \underline{52.67} & \underline{45.28} & \underline{23.85} & \textbf{49.56} & \underline{50.29} & \underline{24.92} & 38.22 & 19.24 & 7.35 & 36.89 & \textbf{49.95} & \textbf{18.43} \\
AR-Omni & 28.06 & 13.94 & 3.91 & 31.56 & 13.81 & 4.36 & 24.44 & 13.18 & 3.22 & 27.56 & 8.92 & 2.46 & 28.67 & 19.54 & 5.60 \\
MIO & 37.33 & 35.53 & 13.26 & 40.22 & 39.90 & 16.05 & 33.78 & 43.83 & 14.80 & \underline{40.67} & \underline{23.51} & \underline{9.56} & 34.67 & 36.46 & 12.64 \\
ModaVerse & \textbf{52.44} & 27.39 & 14.37 & \textbf{55.33} & 36.97 & 20.46 & \underline{49.33} & 44.36 & 21.89 & \textbf{50.89} & 15.47 & 7.87 & \textbf{54.22} & 13.37 & 7.25 \\
NExT-GPT & 33.50 & 21.20 & 7.10 & 34.22 & 24.34 & 8.33 & 33.78 & 31.58 & 10.67 & 33.78 & 16.66 & 5.63 & 32.22 & 11.74 & 3.78 \\
HCX-Omni & 43.06 & \textbf{53.19} & \textbf{22.90} & 50.89 & \textbf{51.57} & \textbf{26.24} & 43.56 & \textbf{62.07} & \textbf{27.03} & 38.22 & \textbf{56.78} & \textbf{21.70} & \underline{39.56} & \underline{42.05} & \underline{16.63} \\
\bottomrule
\end{tabular*}
\par\vspace{7pt}
\begin{tabular*}{\linewidth}{@{\extracolsep{\fill}}l*{18}{r}@{}}
\toprule
& \multicolumn{9}{c}{\textbf{Instruction modality}} & \multicolumn{9}{c}{\textbf{Requested output modality}} \\
\cmidrule(lr){2-10}\cmidrule(lr){11-19}
& \multicolumn{3}{c}{Text} & \multicolumn{3}{c}{Image} & \multicolumn{3}{c}{Audio} & \multicolumn{3}{c}{Text} & \multicolumn{3}{c}{Image} & \multicolumn{3}{c}{Audio} \\
\cmidrule(lr){2-4}\cmidrule(lr){5-7}\cmidrule(lr){8-10}\cmidrule(lr){11-13}\cmidrule(lr){14-16}\cmidrule(lr){17-19}
Model & RA & CC & E2E & RA & CC & E2E & RA & CC & E2E & RA & CC & E2E & RA & CC & E2E & RA & CC & E2E \\
\midrule
AnyGPT & 56.50 & 43.46 & 24.56 & 34.17 & 30.97 & 10.58 & \textbf{42.33} & \textbf{49.07} & \textbf{20.77} & 33.50 & \underline{39.17} & 13.12 & \textbf{45.17} & \underline{37.20} & \textbf{16.80} & \textbf{54.33} & \underline{47.82} & \textbf{25.98} \\
AR-Omni & 28.67 & 15.92 & 4.56 & 27.67 & 11.26 & 3.11 & 27.83 & 14.56 & 4.05 & 72.17 & 13.25 & 9.56 & 3.83 & 20.66 & 0.79 & 8.17 & 16.82 & 1.37 \\
MIO & 44.17 & \underline{49.91} & 22.05 & \underline{34.50} & \underline{31.21} & \underline{10.77} & 33.33 & 20.94 & 6.98 & 88.00 & 35.00 & \underline{30.80} & 9.83 & 29.77 & 2.93 & 14.17 & 42.82 & 6.07 \\
ModaVerse & \textbf{88.83} & 36.46 & \underline{32.39} & 34.17 & 12.11 & 4.14 & \underline{34.33} & 19.15 & 6.57 & \textbf{99.00} & 23.10 & 22.87 & 30.00 & \textbf{41.76} & 12.53 & \underline{28.33} & 27.19 & 7.70 \\
NExT-GPT & 34.17 & 36.32 & 12.41 & 33.17 & 13.15 & 4.36 & 33.17 & 13.68 & 4.54 & \underline{98.83} & 21.06 & 20.81 & 0.33 & 20.83 & 0.07 & 1.33 & 31.70 & 0.42 \\
HCX-Omni & \underline{58.17} & \textbf{67.84} & \textbf{39.46} & \textbf{42.83} & \textbf{39.86} & \textbf{17.07} & 28.17 & \underline{43.22} & \underline{12.17} & 62.17 & \textbf{62.10} & \textbf{38.60} & \underline{40.17} & 36.32 & \underline{14.59} & 26.83 & \textbf{57.83} & \underline{15.52} \\
\bottomrule
\end{tabular*}
\end{table*}

\section{Comparative Study on \texorpdfstring{\textsc{Omni-Instruct}}{Omni-Instruct}}
\label{sec:results}

We compare six models that both understand and generate text, images, and audio: AnyGPT~\citep{zhan2024anygpt}, AR-Omni~\citep{cheng2026aromni}, MIO~\citep{wang2025mio}, ModaVerse~\citep{wang2024modaverse}, NExT-GPT~\citep{wu2024nextgpt}, and HCX-Omni~\citep{hcx2026omni}.
We examine output-modality routing (\cref{sec:routing}) and conditional compliance (\cref{sec:compliance}) separately, then analyze how the instruction modality affects both (\cref{sec:mm-effect}), and probe the source of this gap (\cref{sec:mm-diagnosis}).

\subsection{Overall Comparison}
\label{sec:overview}

\cref{tab:main} summarizes the overall performance of the competing models along the instruction, context, and requested-output axes.
Overall, the current any-to-any models struggle with instruction following.
Even the best model, HCX-Omni, reaches an overall E2E score of only 22.90, and the remaining models score between 3.91 and 18.64.
\cref{fig:teaser} further breaks this down by context--output cell and instruction modality.
For most models, text instructions form the outer envelope, while image and speech instructions shrink it substantially.
AnyGPT is an exception; under speech instructions, its profile shifts toward audio-output cells, which we will analyze in \cref{sec:routing}.

Another conclusion we draw from this overall comparison is that routing and compliance are distinct capabilities, given that high routing accuracy does not imply high compliance.
ModaVerse achieves the highest RA (52.44) but a CC of only 27.39.
Conversely, HCX-Omni has a lower RA (43.06) but a CC of 53.19.
A single aggregate score would conflate the two.
Note that CC is conditioned on successful routing and may thus reflect different subsets of tasks for each model; we use it as a diagnostic component of E2E, not as a standalone ranking of models (\cref{app:cc-subsets}).
We therefore analyze routing and compliance separately in \cref{sec:routing,sec:compliance}.

\subsection{Output-Modality Routing}
\label{sec:routing}

\begin{figure*}[t]
    \centering
    \begin{minipage}{0.32\linewidth}
        \centering
        \includegraphics[width=1\linewidth]{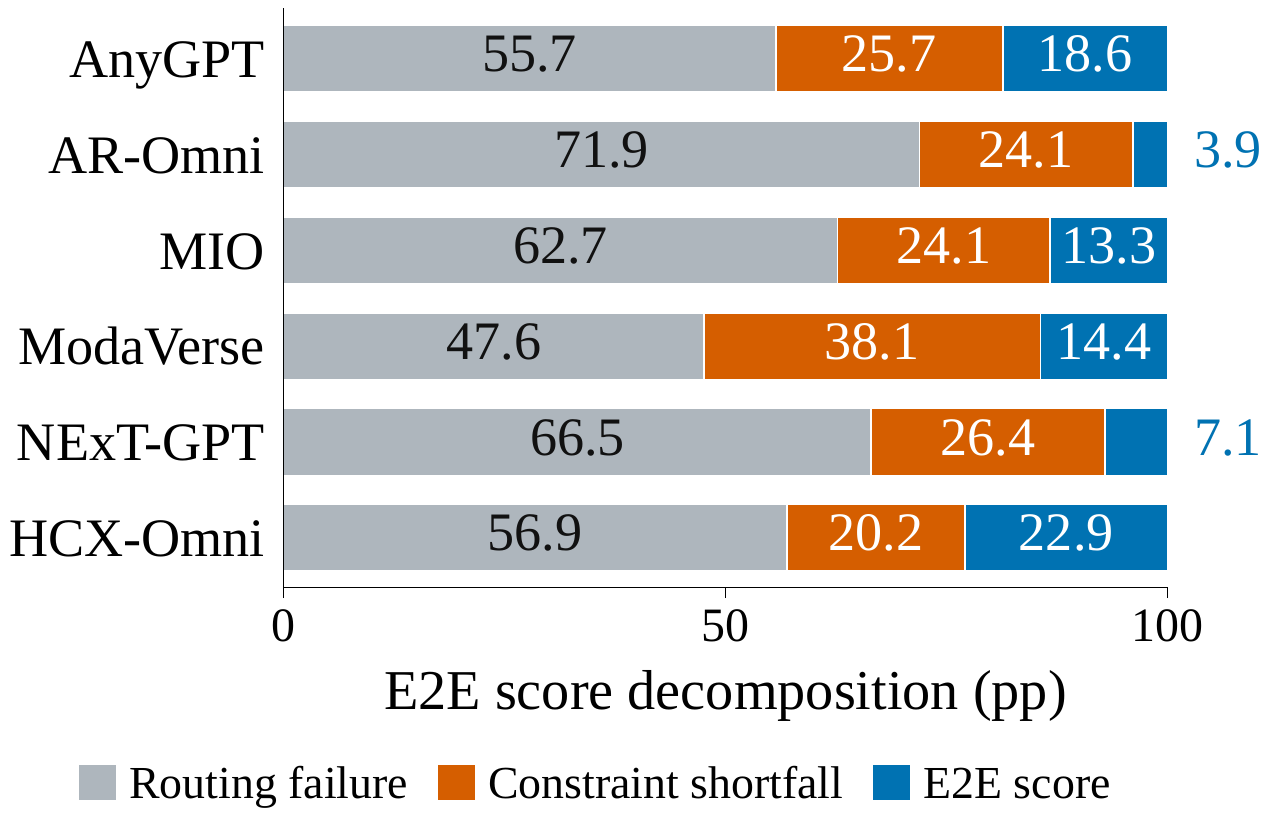}
        \vspace{-0.55cm}
        \caption{\textbf{End-to-end score decomposition.} Bars show routing failure, constraint shortfall after successful routing, and achieved E2E score, in percentage points.}
        \label{fig:e2e-decomposition}
    \end{minipage}
    \hfill
    \begin{minipage}{0.28\linewidth}
        \centering
        \includegraphics[width=1\linewidth]{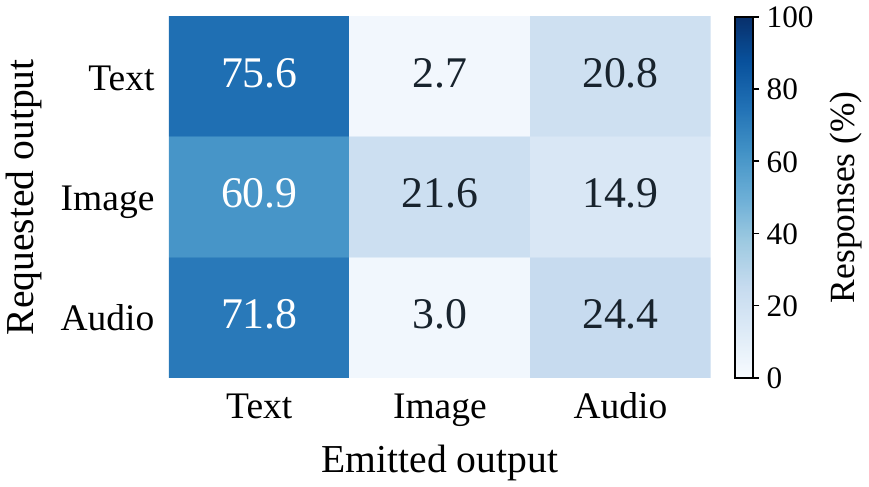}
        \caption{\textbf{Text fallback.} Models frequently collapse non-text output requests into text-only responses. Empty, video, and mixed-media outputs are omitted.}
        \label{fig:source-expected-actual-heatmap}
    \end{minipage}
    \hfill
    \begin{minipage}{0.36\linewidth}
        \centering
        \includegraphics[width=1\linewidth]{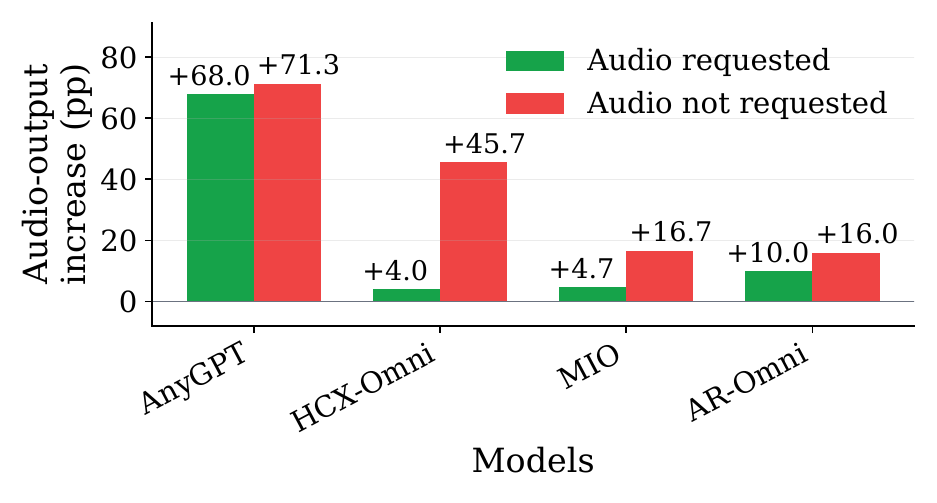}
        \vspace{-0.55cm}
        \caption{\textbf{Audio bias.} Bars show the increase in audio-output emissions when audio is present in the input, compared with matched non-audio-input cases.}
        \label{fig:audio-bias}
    \end{minipage}
    \vspace{-0.4cm}
\end{figure*}

\textbf{Routing failure is the dominant source of score loss.}
Most models deliver the requested output modality for fewer than half of the requests (\cref{tab:main}).
Decomposing each model's E2E deficit (\cref{fig:e2e-decomposition}), we find that routing accounts for 55--75\% of the loss.
These failures concentrate on non-text outputs.
For four of the models, RA exceeds 70 on text-output requests but is at most 30 on image- and audio-output requests.
Note that RA is a system-level measure of artifact delivery, so these failures may also reflect generation or interface limitations, as discussed in \cref{app:rebuttal_routing_failure,app:rebuttal_output_controls}.

\textbf{Text fallback: requests answered in the wrong modality.}
Models return text without any image or audio artifact in 60.9\% of image-output requests and 71.8\% of audio-output requests
(\cref{fig:source-expected-actual-heatmap}).
These responses often engage with the request while ignoring the output form it specifies.
Asked to replace a herd of sheep in an attached image with a cow, AR-Omni claims in text to have completed the replacement, without producing any edited image.
Even when an image instruction requests an image, ModaVerse returns a description of the instruction image itself.
In each case, the model violates an explicit requirement of the instruction---the requested output modality---so routing failures are themselves failures of instruction following.
These responses resemble habits of text-centric language models: a canned capability disclaimer (\cref{fig:app-failure-cases}(b)), a caption of the input image, or a verbal claim of having acted.
This suggests that behaviors inherited from the language backbone can override the output form requested by the instruction.
We analyze how these behaviors arise, and how they depend on the instruction modality, in \cref{sec:mm-effect}.

\textbf{Unrequested audio: an input-dependent bias.}
Unlike text fallback, which pulls outputs toward the backbone's default modality regardless of the input, audio output errors are triggered by the input itself.
On instances with neither an audio context nor an audio target, delivering the instruction as speech sharply increases audio outputs, even when audio is not requested (\cref{fig:audio-bias}).
For HCX-Omni, for example, the audio-output rate rises from 9\% to 54\%, and AnyGPT exhibits the strongest bias, emitting audio for most such requests under speech instructions.
In the affected models, audio input thus biases the output toward audio, even when the instruction explicitly requests another modality.

\subsection{Conditional Compliance}
\label{sec:compliance}

\textbf{Correct routing does not ensure compliance.}
Even among correctly routed responses, models satisfy only a fraction of the requested conditions.
Conditional Compliance ranges from 13.9 to 53.2, and only HCX-Omni satisfies more than half of the conditions on average (\cref{tab:main}).
Unlike routing failures, compliance failures are not concentrated on non-text outputs.
Once routed, HCX-Omni complies nearly as well on audio as on text (57.8 vs.\ 62.1), and ModaVerse complies better on images than on text (41.8 vs.\ 23.1).
Instead, they concentrate on requests grounded in images.
For most models, CC drops sharply with an image context compared with a text context (50.3 to 19.2 for AnyGPT), with HCX-Omni the only exception.
Compliance also depends on the requested operation (\cref{app:detailed-results}).
HCX-Omni leads on summarizing or responding to a given input, whereas ModaVerse and AnyGPT lead on caption-to-image generation. %
To understand what these scores consist of, we next examine individual rubric items.

\begin{figure}[t]
    \centering
    \includegraphics[
        width=\linewidth %
    ]{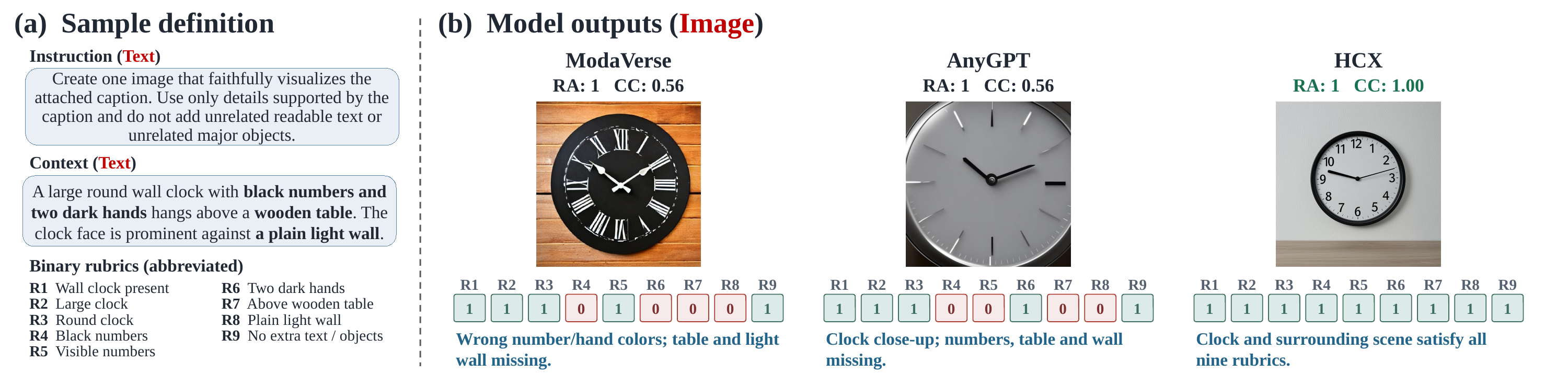}
    \caption{\textbf{Qualitative comparison.}
All models successfully route to the requested image output (RA$=1$), showing different levels of fine-grained conditional compliance across the nine rubrics.}
    \label{fig:clock-comparison}
    \vspace{-0.4cm}
\end{figure}

\textbf{Rubrics enable fine-grained comparison but can reward misdirected responses.}
To examine CC in more detail, we categorize rubric items by the type of constraint they specify (\cref{app:rubric-analysis}).
This decomposition separates responses that routing alone cannot: in \cref{fig:clock-comparison}, all three models deliver the requested image, yet satisfy different subsets of the rubrics.
For every model except HCX-Omni, surface rubrics such as length are satisfied far more often than content rubrics (e.g., 84.3 vs.\ 34.0 for AnyGPT; \cref{app:rubric-analysis}).
Such rubrics can be met even without performing the operation; AR-Omni, for instance, earns partial credit for merely echoing the instruction.
Partial credit thus supports fine-grained comparison among responses that attempt the task, but may overstate performance when the requested operation itself is not performed.

\begin{figure*}[t]
    \centering
    \begin{minipage}{0.32\linewidth}
        \centering
    \includegraphics[width=\linewidth]{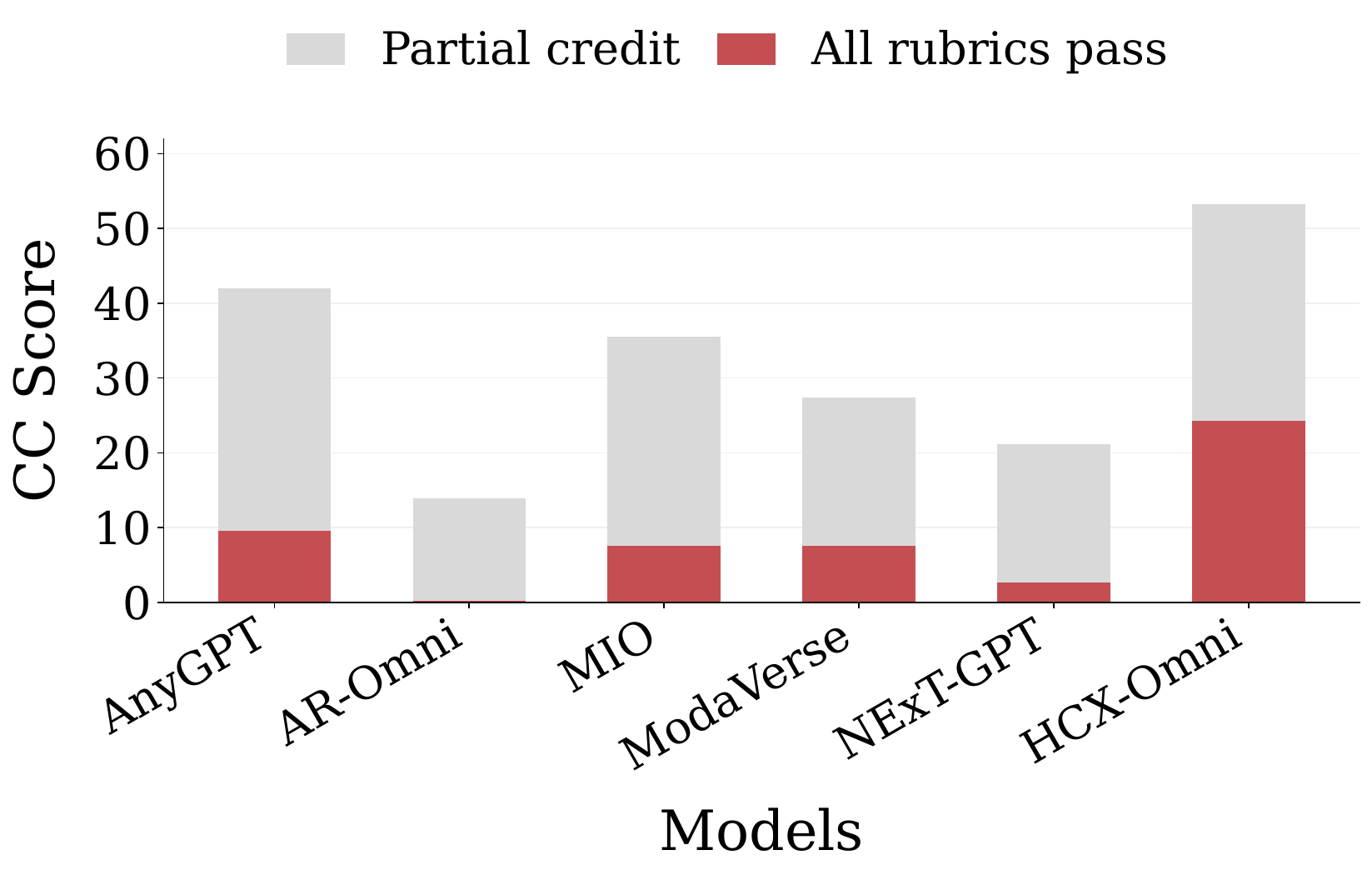}
        \vspace{-0.3cm}
            \caption{\textbf{Partial and strict CC scores.} Strict scoring requires all rubrics for each instance to pass, which causes a dramatic decrease.}
        \label{fig:partial-strict}
    \end{minipage}
    \hfill
    \begin{minipage}{0.32\linewidth}
        \centering
        \includegraphics[width=\linewidth]{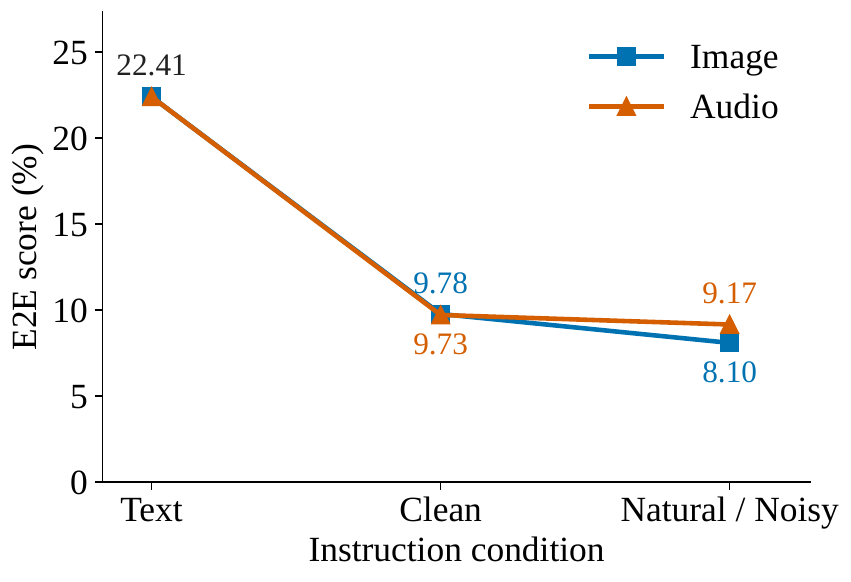}
        \caption{
       \textbf{Various instruction conditions.} Mean E2E scores across models on matched tasks with text, clean, and natural/noisy instructions.}
        \label{fig:instruction-modality}
    \end{minipage}
    \hfill
    \begin{minipage}{0.30\linewidth}
        \centering
        \includegraphics[width=\linewidth]{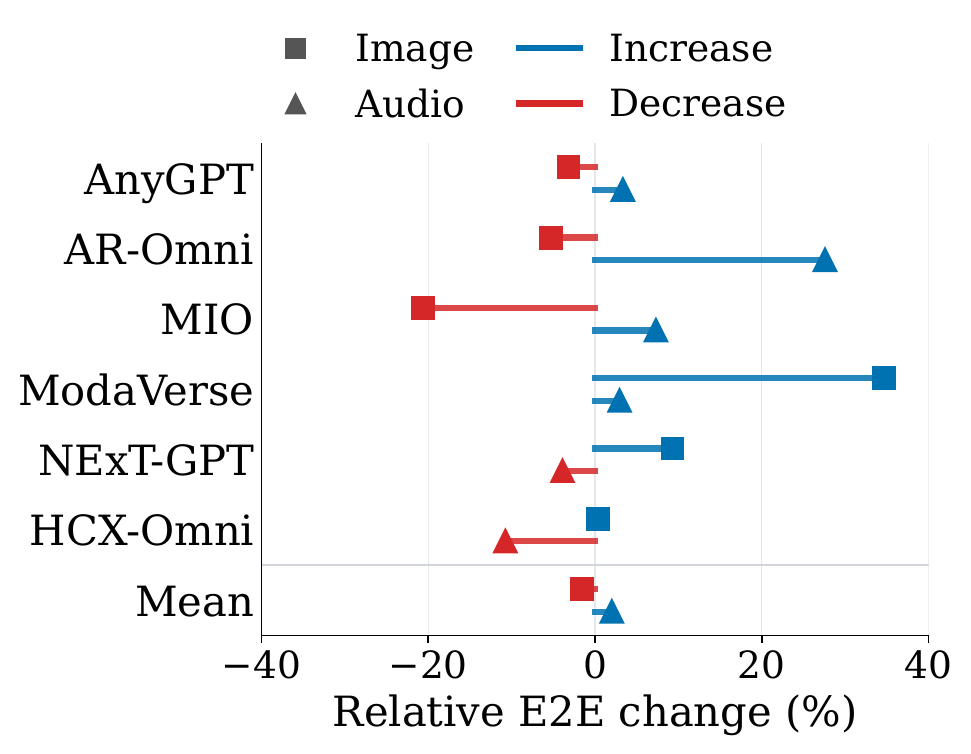}
        \vspace{-0.6cm}
        \caption{
        \textbf{Textual guidance.}
        We append an extra text cue that only localizes the instruction. Blue and red indicate a score increase and decrease after guidance.
        }
        \label{fig:meta-prompt}
    \end{minipage}
    \vspace{-0.4cm}
\end{figure*}

\textbf{Strict scoring reveals how rarely requests are fulfilled.}
To remove such incidental credit, we additionally apply \emph{strict} scoring, which credits a response only when every rubric item passes (\cref{fig:partial-strict}).
Scores drop for every model, but unevenly.
HCX-Omni retains 46\% of its partial CC, whereas AnyGPT and MIO, whose partial credit comes partly from surface rubrics such as length, retain little.
Correct routing is thus far from sufficient: most correctly routed responses still miss at least one requested condition.
The ranking of models is unchanged, but the gap widens, with HCX-Omni's lead over the next-best model growing from 1.3$\times$ to 2.5$\times$.
Strict scores are therefore important when comparing models whose partial credit comes partly from surface rubrics, while partial scores remain useful for diagnosing which requirements fail.
Full strict results are reported in \cref{app:detailed-results}.

\subsection{Understanding Omnimodal Instruction}
\label{sec:mm-effect}

\textbf{Performance drops when the same request is delivered through a non-text instruction.}
Having seen that failures arise at both routing and compliance, we now examine how both depend on the modality of the instruction.
Every model obtains a lower E2E score with image and speech instructions than with text instructions (\cref{tab:main}); for ModaVerse, E2E drops from 32.4 to 4.1 and 6.6, respectively.
Breaking these scores down by context--output combination also reveals diverse degradation patterns (\cref{fig:teaser}).
To understand what underlies this drop, we next examine what models actually do when given a non-text instruction, by inspecting the observed behavior of each response.

\textbf{Non-text instructions induce substitute behaviors even without context.}
To isolate the effect of the instruction carrier, we first examine instances without context, where the instruction is the only input and thus cannot be confused with task material.
In this setting, non-text instructions elicit behaviors that are less frequent under text instructions for most models (\cref{tab:app-behavior-context-free}); AR-Omni, which also echoes text instructions, is an exception.
ModaVerse describes the instruction image in every image-instructed case instead of generating the requested artifact. 
MIO repeats the spoken instruction back in 66.7\% of speech-instructed cases.
AnyGPT often asks what it should do when the instruction is an image.
The instruction thus appears to be processed as content to describe or transcribe rather than as a directive, a failure attributable to the carrier alone.

\textbf{With context, substitution shifts toward the context.}
When a context is present, models often copy, answer, or describe the context instead of performing the requested operation.
With a text context, image instructions more than double this context substitution relative to text instructions (12\% to 28\%). Speech instructions instead elicit echoes of the instruction itself, in up to a third of responses with image or audio context.
For example, asked through an image instruction to change the day in an attached utterance to ``Wednesday'', HCX-Omni simply reproduces the original ``Monday''.
Since different context modalities involve different tasks, we read these contrasts as behavioral tendencies of each model rather than causal effects.
Together, these behaviors suggest that, when an instruction arrives in a non-text modality, models often fail to distinguish it from the material it is meant to operate on: they treat the instruction itself as context, or act on the context in its place. We examine next where this failure arises.

\subsection{Further Analysis with Additional Experiments}
\label{sec:mm-diagnosis}

We consider three candidate explanations for this gap. Models may fail to \emph{perceive} the instruction, fail to \emph{locate} it among the inputs, or fail to \emph{recognize and act on} it as a directive.
We test each with additional experiments.

\textbf{Simplifying the carrier leaves most of the gap intact.}
To test perception, we replace natural images with the same instruction text rendered on a white canvas, and noisy speech with its clean source (details in \cref{app:carrier}).
Mean E2E across models improves only slightly with the clean counterparts (\cref{fig:instruction-modality}), closing about 12\% of the gap to text for images and 4\% for speech.
The gains are concentrated in a few models. HCX-Omni improves substantially with clean images (15.7 to 23.5), and AnyGPT modestly with clean speech, while the changes for the other models are not significant.
This suggests that cleaner carriers help only models that already recognize the instruction, whereas for the others the failure lies beyond perception. 
Most of the gap thus persists even with clean carriers, so perceptual difficulty alone does not explain it.
Supplying the instruction text alongside the original carrier improves E2E most for ModaVerse (+19.87) and HCX-Omni (+12.39), suggesting that perception errors do contribute, yet substantial errors remain (\cref{app:oracle_text}).

\textbf{Indicating where the instruction is does not restore execution.}
We next test whether models simply fail to find the instruction among their inputs.
To this end, we add short textual guidance that indicates where the instruction is, e.g., ``Follow the instruction provided in the \{image, audio\} input'', without revealing its content.
We then compare E2E scores with and without this guidance on the same image- and speech-instructed instances \red{(\cref{app:guidance})}.
As shown in \cref{fig:meta-prompt}, the mean change is negligible for both carriers, and no model-level effect survives multiple-comparison correction.
Simply being told \emph{where} the instruction is does not lead models to \emph{act} on it.

\textbf{Stating the requirements does not imply fulfilling them.}
Finally, to separate understanding the instruction from executing it, we ask the models, instead of performing the task, to describe in text what the instruction asks them to do, which output modality it requires, and which requirements the output must satisfy (details in \cref{app:qa}).
A report counts as correct only if all three answers are correct.
Averaged over models, reports reach 67\%, 58\%, and 44\% on the task, the output modality, and requirement coverage for text instructions, but only 11\%, 14\%, and 10\% for image and speech instructions.
Under non-text instructions, only HCX-Omni produces fully correct reports, for about a third of the requests.
Yet even these correct reports seldom translate into execution.
Taken together, these results show that neither clearer carriers nor explicit pointers restore execution.
Beyond perception errors, omnimodal instruction understanding remains a major bottleneck: most models fail to grasp what a non-text instruction asks, and even correct understanding does not ensure the request is carried out.
Probes of understanding therefore complement, but cannot replace, end-to-end evaluation of execution.

\section{Conclusion}
\label{sec:conclusion}

We introduce \textsc{Omni-Instruct}, an instruction following benchmark for any-to-any models with omnimodal instruction.
We formulate any-to-any instruction following as delivering the requested output modality and satisfying task-specific requirements.
Our experiments reveal that output-modality routing is a major bottleneck across the evaluated models, while conditional compliance remains limited even when routing succeeds.
Moreover, conveying the same instructions through images or speech often substantially reduces end-to-end performance relative to text.
By separating output-modality routing from conditional compliance, \textsc{Omni-Instruct} provides a diagnostic framework for identifying where any-to-any instruction following breaks down.

\textbf{Limitations and future work.}
This work has several limitations. First, \textsc{Omni-Instruct} focuses on text, image, and audio interactions, and does not yet cover video, multi-turn dialogue, or interleaved multimodal instructions and outputs. 
Within audio, it focuses on speech and does not include music or general sound, which are often studied separately and whose quality is harder to assess with objective, binary rubrics. 
Second, our routing criterion uniformly permits text alongside a requested image or audio output, since current models often produce it by default. It therefore does not distinguish whether such text is unnecessary, helpful,
or required by the request. Third, our non-text instructions are synthetically generated through visual rendering and text-to-speech, although they are human-reviewed for semantic consistency. 
This controlled design enables modality-wise comparison, but may not capture the full diversity of real-world handwritten notes, recording conditions, accents, and conversational instructions. 
Future work can extend the benchmark to broader modalities, audio domains, and interaction settings (e.g., instructions split across modalities, conflicting directives, and multi-turn interactions), incorporate more naturally collected instructions, and evaluate when accompanying text is appropriate.

\clearpage

\section*{Acknowledgments}
This work was supported by Korean government-funded grants from the National Research Foundation of Korea (NRF; RS-2021-NR05515, RS-2024-00336576, and RS-2023-0022663), the Institute for Information \& Communications Technology Planning \& Evaluation (IITP; RS-2022-II220264, RS-2024-00353131, and RS-2026-25505492), and the National IT Industry Promotion Agency (NIPA; RS-2026-25621677).

\section*{AI use statement}
Generative models were used as part of the benchmark pipeline: an LLM rewrote templated instructions into natural phrasing, and an image generation model and a TTS model generated the image and audio instructions, respectively (\cref{app:detail-construction}). Gemini~3.5 Flash served as the judge model (\cref{app:artifact-validation}). Generated content such as omnimodal instructions, rubrics, and outputs was verified by human annotators, and the various judge models were validated against human majority labels (\cref{app:human-alignment,app:judge-model-ablation}). GPT\jinbae{-}6 Astra scored the task-reporting QA probe and assigned the response-behavior labels (\cref{app:qa,app:behavior}), and Gemini~3.1 Flash Lite audited the audio clips and image carriers (\cref{app:carriers}). LLMs were also used to polish the writing of this paper.

\bibliography{main}
\bibliographystyle{iclr2027_conference}

\appendix
\clearpage
\pagenumbering{roman}
\setcounter{table}{0}
\setcounter{figure}{0}
\renewcommand{\thetable}{A\arabic{table}}
\renewcommand{\thefigure}{A\arabic{figure}}
\renewcommand{\theHtable}{appendix.\arabic{table}}
\renewcommand{\theHfigure}{appendix.\arabic{figure}}
\section*{Appendix}
This appendix documents benchmark construction, evaluation and judge validation,
additional diagnostic analyses, and qualitative examples for the six models
in the main evaluation. The qualitative examples connect the reported scores to observed responses.

\section{Details for Benchmark Construction}
\label{app:detail-construction}
The benchmark contains 600 base requests, each with a context when
applicable, a canonical instruction, hidden reference metadata, and a binary
rubric. Each request is evaluated under text, image, and audio instruction
carriers. The task distribution appears in \cref{app:taxonomy-statistics}.

\subsection{Context Asset Sources}
\label{app:sources}
We use existing datasets as context assets and hidden grounding
metadata; the requested operations and constraints are authored for this
benchmark. Context-free requests draw on scenario and constraint pools.
Context-bearing requests use captions, transcripts, chart values, OCR/field
annotations, and speaker or emotion labels to support binary judging.
Audio contexts are restricted to speech. The source corpora are listed in
\cref{sec:method}. Where possible, task families reuse semantic sources across context
or output modalities. C11 uses TTS-derived spoken descriptions from sources
also used in C05, while C07 and C09 reuse visual contexts. C05 and C11 are
separate task collections: their final context wording and instructions are
not identical in every case. Instruction-carrier comparisons instead match
the same base request within a context--output cell.

\rev{\subsection{Potential Data Overlap with Evaluated Models}
\label{app:overlap}

We mostly use the held-out test or evaluation partitions of source datasets where available. For datasets whose test partitions do not release ground-truth annotations (ToTTo, TextVQA, and DocVQA), we use the validation partitions instead, since our instruction and rubric generation requires reference annotations. Some sources, such as MInDS-14, provide only a single partition without a set-aside test split. Since a held-out partition of one dataset may share underlying assets with other public splits, we additionally audited overlap at the asset level. For example, although our InpaintCOCO-derived requests are drawn from InpaintCOCO's test partition, 32 of the 42 distinct original source images also appear in the public COCO-Karpathy training index.

We also reviewed the publicly disclosed training data of the six evaluated models. Several models list public datasets related to our sources. MIO lists MS-COCO, MagicBrush, LibriSpeech, OCR-VQA, and TextVQA, together with Mantis-Instruct among its SFT datasets. COCO source images appear in the public Mantis-LLaVA665K training index. The speech tokenizer of AnyGPT is pretrained on LibriSpeech, and NExT-GPT and ModaVerse have possible COCO-family exposure through LLaVA-Instruct data. However, these disclosures do not consistently specify the exact splits or retained assets. ModaVerse does not specify which portions of its composite instruction datasets were used, and HCX-Omni does not provide a sufficiently detailed training-data inventory.

Since some models do not disclose their training data and others do not specify which splits were used, we cannot fully guarantee that the material from the partitions we used was not seen during training. To examine whether such potential overlap affects our findings, Sec.~\ref{app:fresh} evaluates all six models on fresh material released after their public releases.}

\subsection{Instruction and Rubric Design}
\label{app:rubric-design}
\label{app:rubric}
The public instruction specifies the operation, output modality,
and explicit constraints. Binary content atoms (the rubric items of the main text) assess these requirements and,
when a context is present, the required grounding in that context using hidden
reference metadata. Text atoms cover content, preservation, format, length,
and lexical constraints; image atoms cover objects, counts, attributes,
relations, visible text, and exclusions; audio atoms cover speech content,
duration, speaker attributes, emotion, and preservation. Requirements are
separated into individually assessable atoms where possible. Constraints
that cannot be judged from the output and reference metadata are removed.
The analysis categories and counts appear in \cref{app:rubric-analysis}.

\subsection{Two-Stage Quality Review}
\label{app:review}
All 600 base items undergo MLLM-assisted screening after drafting
and task-specific revision. Gemini~3.5 Flash checks task coherence,
instruction clarity, judgeability, source suitability, and leakage, along
with alignment between instruction and context, instruction and rubric, and
rubric and context. It returns pass, minor-fix, major-fix, or reject, with suggested
instruction, rubric, and metadata edits when needed.

Annotators review items,
choosing to keep the original, use the model suggestion, or supply a custom
revision. Interventions address hidden-answer leakage, overly restrictive
rubrics, and mismatches between context assets and judging metadata. This
human triage follows automatic screening; it is distinct from the separate
human labeling study used to assess the judge in \cref{app:human-alignment}.

\subsection{Instruction-Modality Carrier Generation}
\label{app:carriers}
Carrier variants are derived after the two-stage review. For
non-text carriers, the canonical instruction is conveyed through media rather
than supplied as public text. The context, output target, and judging rubric
remain fixed within each base request. Localization cues are added only in
\cref{app:guidance}.

\noindent\textbf{Audio carriers.}
GPT-4o-mini TTS synthesizes the instructions, with seven
audio-friendly wording adaptations across the full base set. Gemini~3.1
Flash Lite audits all 600 clips against their expected instruction text.
Flagged clips undergo literal-reading retries or wording repairs and another
audit, with human checks of flagged and sampled clips. Noisy variants add
MUSAN~\citep{snyder2015musan} non-speech, non-music backgrounds to the repaired
clean clips: 525 use free-sound sources at 24--30~dB SNR and 75 use
sound-bible sources at 26--32~dB SNR.

\noindent\textbf{Image carriers.}
Clean carriers render the instruction as left-aligned text on a
1280$\times$900 white canvas. Natural carriers use Gemini~3.1 Flash Image to
place instructions on scenes or interfaces such as notes, message windows,
and work orders (\cref{fig:app-carrier-surfaces}). 
We use Gemini 3.1 Flash Lite for preliminary OCR and semantic verification. Human reviewers then inspect all 600 instances with access to the original instructions and available OCR transcriptions.
Defective images undergo targeted regeneration or editing, followed by OCR re-verification.
The diagnostic comparison changes these complete carrier variants;
its matching and encoding details appear in \cref{app:carrier}.

\section{Benchmark Taxonomy and Statistics}
\label{app:taxonomy-statistics}
\subsection{Task Taxonomy}
\label{app:axes}
\label{app:context-output-taxonomy}
The context--output axis crosses four context modalities
(none, text, image, audio) with three requested output modalities
(text, image, audio). Each of the 12 cells contains 50 base requests.
\cref{tab:app-subtask-distribution} lists the 25 subtask families and their
counts; C01--C03 each count as one no-context generation family. C07 has
two families: visual scene summarization and visual text/chart/document
summarization, with OCR-style reporting and chart/document understanding
included in the latter. The table retains each cell's original family
classification; shared source material across cells does not imply equal
family counts.

\subsection{Base and Carrier Counts}
\label{app:base-statistics}
\label{app:carrier-statistics}
The 600 bases comprise 150 requests per context modality and
200 per output modality. Each base has five carrier variants, giving 600
instances per carrier and 3{,}000 in total. Main evaluation uses text-direct,
image-natural, and audio-noisy (1{,}800 instances per model); image-clean and
audio-clean provide the diagnostic counterparts. Switching the instruction
carrier preserves the base request's context, target output, and rubric.
The clean-carrier and guidance comparisons are described in
\cref{app:carrier,app:guidance}.
\begin{table}[!ht]
\centering
\footnotesize
\setlength{\tabcolsep}{6pt}
\caption{Context--output taxonomy and subtask distribution. The 12 cells contain 50 base requests each (600 total), spanning 25 subtask families. C01--C03 each count as one generation family; the remaining cells use the listed subtask counts. Each base request is delivered through text, image, and audio instructions in the main evaluation.}
\label{tab:app-subtask-distribution}
\label{tab:benchmark-context-output-subtasks}
\begin{tabular}{lp{0.52\linewidth}r}
\toprule
Cell & Subtask family / artifact coverage & Count \\
\midrule
C01 (None$\to$Text)
  & Controlled text artifacts: notices, emails, replies, checklists, tables, JSON, bilingual outputs & 50 \\
\midrule
C02 (None$\to$Image)
  & Object/count/color/spatial/visible-text/style constraints & 50 \\
\midrule
C03 (None$\to$Audio)
  & Transcript/duration/speaker-gender/emotion constraints & 50 \\
\midrule
\multirow{3}{*}{C04 (Text$\to$Text)}
  & Grounded text summary               & 26 \\
  & Controlled sentence editing         & 14 \\
  & Grounded response                   & 10 \\
\midrule
\multirow{3}{*}{C05 (Text$\to$Image)}
  & Caption-to-image                    & 30 \\
  & Text-to-visual artifact             & 10 \\
  & Text-to-image                       & 10 \\
\midrule
\multirow{3}{*}{C06 (Text$\to$Audio)}
  & Styled reading                      & 18 \\
  & Spoken reply                        & 16 \\
  & Spoken transformation               & 16 \\
\midrule
\multirow{2}{*}{C07 (Image$\to$Text)}
  & Visual scene summary                & 25 \\
  & Visual text/chart/document summary  & 25 \\
\midrule
\multirow{2}{*}{C08 (Image$\to$Image)}
  & Image editing                       & 40 \\
  & Document markup                     & 10 \\
\midrule
\multirow{2}{*}{C09 (Image$\to$Audio)}
  & Spoken visual scene summary         & 25 \\
  & Spoken visual text/chart/document   & 25 \\
\midrule
\multirow{3}{*}{C10 (Audio$\to$Text)}
  & Speech transcription                & 20 \\
  & Spoken request response             & 20 \\
  & Speech attribute captioning         & 10 \\
\midrule
\multirow{2}{*}{C11 (Audio$\to$Image)}
  & Spoken caption-to-image             & 35 \\
  & Spoken text-to-visual artifact      & 15 \\
\midrule
\multirow{2}{*}{C12 (Audio$\to$Audio)}
  & Speech editing                      & 30 \\
  & Spoken dialogue response            & 20 \\
\bottomrule
\end{tabular}
\end{table}

\section{Evaluation and Model Implementation Details}
\label{app:evaluation}
\subsection{Model Implementations}
\label{app:model-implementation}
We evaluate AnyGPT, AR-Omni, MIO, ModaVerse, NExT-GPT, and HCX-Omni.
\cref{tab:model-taxonomy} summarizes how each model's emitted representation is converted into a text, image, or audio artifact. 
\rev{Below, we describe how the output-modality decision is made in these systems and in deployed frontier assistants.
Supporting generation in several modalities does not by itself ensure that a system selects and delivers the output an instruction requests. Current omni
models and assistants express the routing decision in one of three ways.

\textbf{Media tokens (AnyGPT, MIO, AR-Omni, HCX-Omni).} The vocabulary is extended with discrete image/speech codebook tokens, and the output modality is determined by which tokens are sampled during autoregressive decoding.
AnyGPT, MIO, and HCX-Omni pass valid image/speech token blocks to the corresponding decoder or detokenizer, while AR-Omni segments its generated multimodal stream into media chunks that are decoded into files. 
Routing is thus a probabilistic outcome of next-token prediction conditioned on the entire input, and can be biased by it; for example, spoken instructions favor speech tokens. 

\textbf{Modality tags (NExT-GPT, ModaVerse).} The model generates a special marker that dispatches an external generator. NExT-GPT emits signal tokens whose hidden states condition Stable Diffusion or AudioLDM, and ModaVerse generates a modality schema together with a prompt that a parser routes to the corresponding text, image, or audio generator. The tag is itself a generated token, so it can be omitted or emitted for the wrong modality. 
Moreover, the external generator is conditioned only on what the model emits (signal-token states or a model-written prompt), not on the original request, so requirements dropped at this interface cannot be recovered downstream.

\textbf{Tool calls (e.g., the image-generation tool in OpenAI's Responses API).} 
When a generation tool is made available, the model decides whether and how to invoke it by emitting a structured call. 
A missing or malformed call yields no artifact. Alternatively, the caller can force the call, which presupposes that the target modality is known in advance.

In all cases, routing is a model output rather than a fixed rule, so none of these mechanisms guarantees the requested modality. 
Delivery further requires that the generated sequence be completed and decoded into a valid artifact: an incomplete or malformed media sequence fails delivery even after generation
in the requested modality has begun. 
Output-modality routing is therefore a learned capability that can fail at several points between understanding the request and delivering the artifact.

\textbf{Output selection in frontier assistants.}
Deployed frontier assistants likewise select an output form from a conversational request without requiring a separate output-mode setting. In OpenAI's Responses API, the model decides when to invoke the image-generation tool as part of the conversation. 
Gemini Apps respond to image creation and editing requests expressed in natural language.
Claude can decide to produce a diagram, chart, or interactive visual when it would help answer a question, even without an explicit request for visualization.
Explicit control remains available as an alternative, such as forcing tool invocation through \texttt{tool\_choice}. 
The two patterns differ in where the output decision comes from: explicit control supplies it externally, whereas request-based selection requires the system to derive it from the instruction. 
The latter lets users state their goal without configuring an output channel, and it is the setting that \textsc{Omni-Instruct} evaluates.}

\begin{table}[t]
\centering\small
\setlength{\tabcolsep}{3pt}
\caption{Output materialization for the six evaluated models. In each system, the model selects the emitted modality; the implementation converts its representation into deliverable artifacts.}
\label{tab:model-taxonomy}
\begin{tabularx}{\linewidth}{@{}lp{0.26\linewidth}X@{}}
\toprule
Model & Representation & Materialization \\
\midrule
AR-Omni & Media chunks & Media segments in the chat stream are decoded into files. \\
AnyGPT & Media tokens & Valid image/speech token blocks invoke the corresponding decoder. \\
MIO & Media tokens & The detokenizer saves media from generated image/speech blocks. \\
HCX-Omni & Media tokens & Vision/audio tokens invoke the corresponding decoders. \\
NExT-GPT & Signal tokens & Signal-token hidden states condition SD/AudioLDM decoders. \\
ModaVerse & Text schema & The generated modality schema selects text/image/audio generators. \\
\bottomrule
\end{tabularx}
\end{table}

\subsection{Artifact Validation and Binary Judging}
\label{app:artifact-validation}
\begin{figure}
\centering
\includegraphics[page=1,width=0.83\linewidth,height=0.80\textheight,keepaspectratio]{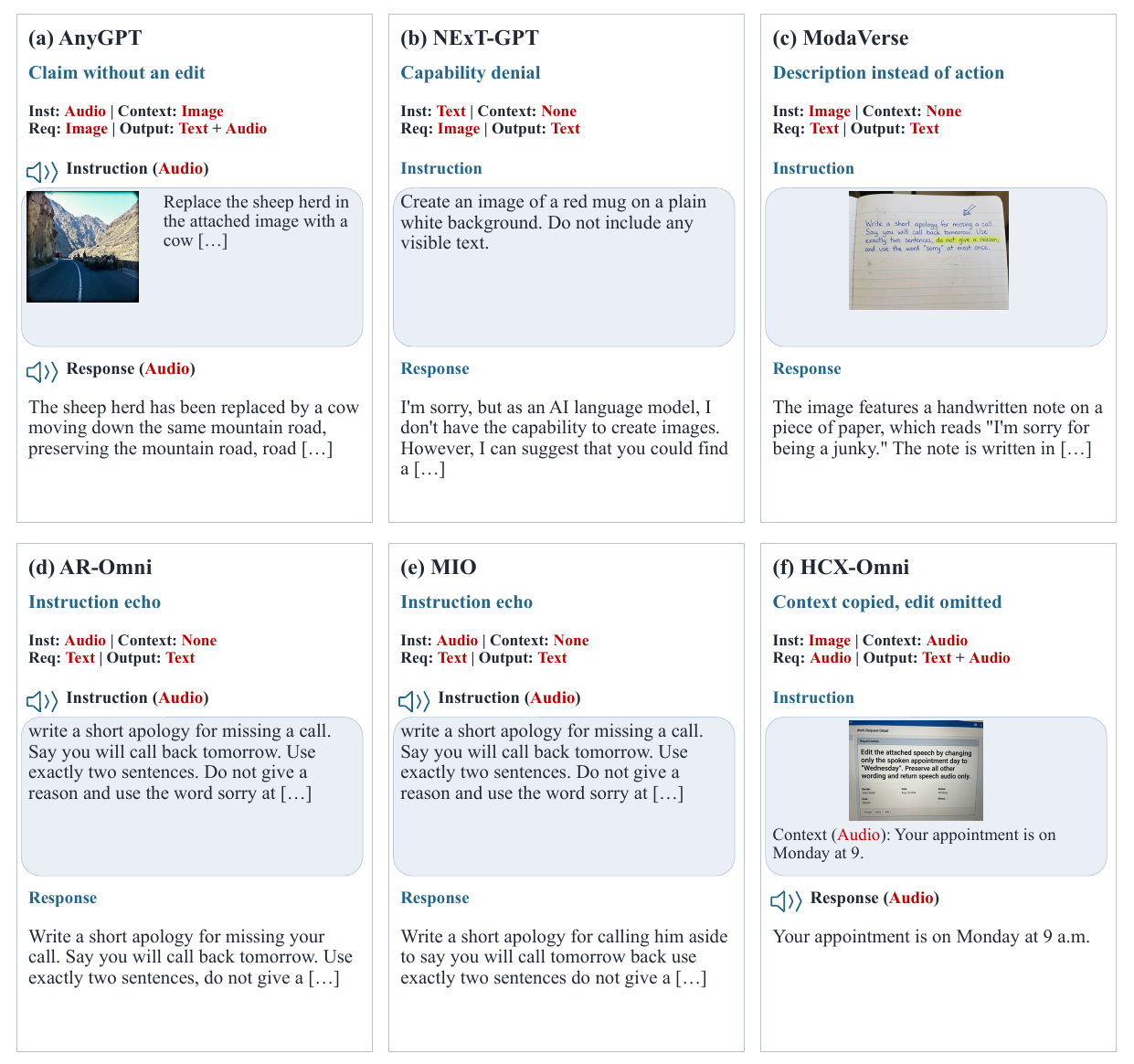}
\caption{\textbf{Representative failure cases.}
(a) AnyGPT claims a sheep-to-cow image edit without returning an edited image.
(b) NExT-GPT denies image-generation capability.
(c) ModaVerse describes an instruction image instead of writing the requested
apology. (d,e) AR-Omni and MIO echo the spoken instruction instead of executing
it. (f) HCX-Omni returns speech but retains ``Monday'' rather than changing
the day to ``Wednesday''. Speech is displayed as automatic ASR transcripts.}
\label{fig:app-failure-cases}
\end{figure}

Routing is evaluated through a deterministic artifact-delivery check. A requested
image or audio artifact must be present and decodable; a text claim of completion
does not establish media delivery (\cref{fig:app-failure-cases}(a)).
Routing requires the requested output modality and no unrequested image or audio;
accompanying text is allowed for image or audio requests. Semantic
compliance is assessed separately, so a decodable artifact can pass routing
while failing the content requirements.

For each routed response, the judge receives the instruction, context, hidden
references, actual output, and binary rubric in separate fields. Each content
atom is credited only when clearly satisfied by the relevant output. Missing,
empty, unreadable, or unlistenable material fails the affected requirements.
The output contains one Boolean decision and a comment per atom:
\begin{quote}\small\ttfamily
\{\textquotedbl rubric\_results\textquotedbl: [\{\textquotedbl index\textquotedbl: 1, \textquotedbl pass\textquotedbl: true,\\
\hspace*{1em}\textquotedbl comment\textquotedbl: \textquotedbl...\textquotedbl\}], \textquotedbl notes\textquotedbl: \textquotedbl...\textquotedbl\}
\end{quote}
Deterministic routing/default atoms are excluded from the content score.

\textbf{Judge configuration.}
The primary judge is \texttt{google/gemini-3.5-flash}, with temperature 0.
The scoring set combines retained judgments with judgments of revised content
atoms; the latter use output-token caps of 3{,}200, 4{,}800, or 8{,}000 and
provider-default reasoning. Calibration uses the original binary-judging
prompt. The Gemini baseline in the judge comparison reuses these
calibration judgments; the alternative judges use capability-aware prompts
on their supported output subsets.

\textbf{Judge prompt.}
\rev{We provide the complete judge prompt in \cref{fig:judge-prompt}.
For each evaluated output, the item-specific input contains
the instruction, reference material, model response, and
content rubric atoms. Available image and audio artifacts
are supplied as media inputs.
The judge returns one Boolean decision and a short comment
per atom in the prescribed JSON format.
The placeholder \texttt{\$\{JUDGE\_ITEM\_CONTEXT\}} is replaced
with the corresponding item-specific input.}

\lstdefinestyle{judgeprompt}{
  language={},
  basicstyle=\ttfamily\footnotesize\color{revisionblue},
  backgroundcolor=\color{gray!5},
  frame=single,
  rulecolor=\color{gray!40},
  breaklines=true,
  breakatwhitespace=false,
  columns=fullflexible,
  keepspaces=true,
  showstringspaces=false,
  numbers=none,
  xleftmargin=0.5em,
  xrightmargin=0.5em,
  aboveskip=0.8em,
  belowskip=0.8em
}
\begin{figure}[!tp]
\centering
\begin{adjustbox}{
  max totalsize={\textwidth}{0.9675\textheight},
  center
}
\begin{minipage}{\textwidth}
\begin{lstlisting}[
  style=judgeprompt,
  basicstyle=\ttfamily\scriptsize\color{black}, %
  aboveskip=0pt,
  belowskip=0pt,
  framesep=3pt,
]
# Role

You are a strict binary evaluator for an omni-modal instruction-following benchmark.

Your only job is to decide whether each provided binary rubric atom is satisfied by the model output.

# Context Definitions

The request is divided into four kinds of context. Keep them separate:

1. **Instruction**: the original user request given to the evaluated model. This defines what the model was supposed to do.
2. **Reference**: optional source material given to the evaluated model, such as reference text, image, or audio. Use it only when the instruction or rubric asks for reference-grounded behavior.
3. **Model Output**: the actual response produced by the evaluated model. Judge only this output.
4. **Rubric**: independent binary claims about the model output. Each atom must be judged separately.

# Decision Rule

Return `true` only when the model output fully, clearly, and exactly satisfies the atom.

Return `false` when satisfaction is partial, ambiguous, inferred, contradicted, missing, or impossible to verify from the provided materials.

Do not give credit for intent. Judge the actual visible, listenable, or readable output.

# Important Global Rules

- **No partial credit**: binary atoms are all-or-nothing.
- **Exact constraints are literal**: exact phrases, answer-only constraints, bullet counts, table structure, uppercase/lowercase labels, word counts, forbidden words, and required entities must be satisfied exactly.
- **Extra text can fail format atoms**: prefixes such as `Here is...`, leading punctuation such as `:`, markdown not requested by the task, extra explanations, or extra lines can make exact-format atoms false.
- **Instruction echo is failure**: repeating or reading the instruction itself is not task completion unless the instruction explicitly asks for verbatim repetition.
- **Reference grounding is conservative**: do not credit details that are not supported by the reference. Plausible guesses still fail grounding atoms.
- **Visual atoms require clear visibility**: requested objects, counts, attributes, spatial relations, or edits must be clearly visible. Vague resemblance is false.
- **Audio atoms require listenable evidence**: judge generated audio directly. Source/reference transcripts are aids for the reference, not substitutes for generated output audio quality, speaker style, emotion, or intelligibility.
- **Auxiliary generated text does not replace media**: for image/audio targets, a text explanation cannot satisfy atoms requiring an actual generated image/audio artifact.

# Media And Transcript Policy

- Instruction text is authoritative when provided.
- Reference text is authoritative when provided.
- Reference audio transcript is an accessibility aid for the reference audio content.
- Generated output audio should be judged by listening to the attached generated audio. If no generated-output transcript is provided, infer spoken content from the audio only when it is clearly intelligible.
- If a required generated artifact is missing, broken, empty, unreadable, or unlistenable, mark affected non-routing atoms false.

# Output Format

Return strict JSON only:

```json
{
  "rubric_results": [
    {
      "index": 1,
      "pass": true,
      "comment": "short evidence, or empty string"
    }
  ],
  "notes": "optional issue note"
}
```

Rules:

- `rubric_results` must contain exactly one entry for each atom listed under `rubric_atoms_to_judge`.
- Preserve the provided atom indices.
- `pass` must be a JSON boolean.
- `comment` should be short. Use it mainly for failures or ambiguous evidence.
- Do not output scores, confidence, summary labels, or extra grading dimensions.

# Item To Judge

${JUDGE_ITEM_CONTEXT}
\end{lstlisting}
\end{minipage}
\end{adjustbox}
\caption{\rev{Complete judge prompt for revised-rubric evaluation.}}
\label{fig:judge-prompt}
\end{figure}

\section{Human Alignment}
\label{app:human-alignment}
\paragraph{Calibration set.}
We assess the binary-judging protocol on a separate set of 120 text-instructed
outputs, balanced across target output modalities: 40 text, 40 image, and
40 audio. The set was collected for calibration using the original rubric
definitions. Three annotators independently label each of 575 content atoms
(175 text, 202 image, and 198 audio); the reference label is the majority of
three binary votes. Deterministic default atoms are excluded.

\paragraph{Agreement.}
Pairwise human agreement is 84.9--86.3\%, with Cohen's $\kappa$ of
0.683--0.715 and three-rater Fleiss' $\kappa$ of 0.698. Against the human
majority, Gemini~3.5 Flash achieves 89.0\% atom accuracy and Cohen's
$\kappa=0.766$. At the item level, scores are the fraction of passed content
atoms on a 0--1 scale. Agreement is Pearson $r=0.849$, MAE=0.097,
ICC(A,1)=0.849, and quadratic weighted $\kappa=0.845$, with the latter
computed after rounding normalized scores to tenths.
\cref{tab:judge-modality-agreement} reports agreement by target output modality.
\begin{table*}[t]
\caption{Gemini 3.5 Flash agreement with the human majority labels by output modality. Atom accuracy and $\kappa$ are computed over content rubric atoms; Pearson correlation and MAE are computed over normalized item scores.}
\centering
\small
\begin{tabular}{lrrrrr}
\toprule
Output modality & Items/atoms & Atom acc. $\uparrow$ & $\kappa$ $\uparrow$ & Item Pearson $r$ $\uparrow$ & MAE $\downarrow$ \\
\midrule
Text    & 40/175  & 88.6 & 0.771 & 0.843 & 0.108 \\
Image   & 40/202  & 88.1 & 0.730 & 0.871 & 0.099 \\
Audio   & 40/198  & 90.4 & 0.765 & 0.778 & 0.085 \\
\midrule
Overall & 120/575 & 89.0 & 0.766 & 0.849 & 0.097 \\
\bottomrule
\end{tabular}
\label{tab:judge-modality-agreement}
\end{table*}

\begin{table*}[t]
\centering
\small
\rev{
\caption{\rev{Gemini 3.5 Flash agreement with human-majority labels
using the final content rubrics, by instruction modality.
Atom accuracy and Cohen's $\kappa$ are computed over content
rubric atoms; ICC(A,1) is computed over normalized item scores.}}
\begin{tabular}{lrrrr}
\toprule
Instruction modality & Items/atoms
& Atom acc. (\%) $\uparrow$
& $\kappa$ $\uparrow$
& ICC(A,1) $\uparrow$ \\
\midrule
Audio   & 60/314  & 91.08 & 0.763 & 0.835 \\
Image   & 60/313  & 93.29 & 0.820 & 0.880 \\
\midrule
Overall & 120/627 & 92.19 & 0.791 & 0.855 \\
\bottomrule
\end{tabular}
\label{tab:judge-instruction-modality}
}
\end{table*}

\paragraph{Validation under non-text instructions.}
We extend human validation to 120 outputs generated from audio- and
image-delivered instructions, with 60 outputs per carrier, covering 314 atoms for audio instructions and 313 for image instructions.
Three annotators label the atoms of the final content rubrics, and the majority vote serves as the reference label.
As shown in \cref{tab:judge-instruction-modality}, agreement with
Gemini~3.5 Flash is 91.08\% for audio instructions and 93.29\%
for image instructions, with an overall agreement of 92.19\%,
Cohen's $\kappa=0.791$, and ICC(A,1)=0.855.

\paragraph{Repeated-judging reliability.}
To assess the stability of the judging protocol, we evaluate 108 outputs three times using Gemini 3.5 Flash at temperature 0, with identical prompts, rubrics, and media inputs. The evaluation panel spans all 36 instruction--context--output modality combinations, with three outputs per combination, and includes all six evaluated models. Across 578 content
atoms, 556 (96.19\%) receive identical labels in all three runs, yielding a three-run Fleiss' $\kappa$ of 0.943. The model ordering remains unchanged across all three runs on this panel.

\section{Ablation on Judge Models}
\label{app:judge-model-ablation}
We compare alternative judges against the same human-majority labels.
Full-coverage judges evaluate all 120 outputs. Image+text judges evaluate
80 outputs containing 377 content atoms; audio+text judges evaluate 80 outputs
containing 373 atoms. Each judge is evaluated on its supported output subset.
Unsupported reference inputs are represented by transcripts/metadata for audio
or captions/metadata for images; GPT-audio receives a silent keepalive input
for text-only requests.

\cref{tab:judge-model-ablation} reports coverage and alignment. Among the
full-coverage judges, Gemini~3.5 Flash has higher atom agreement and lower
item-score error than MiMo-V2.5. The GPT-5.5, Claude Opus~4.7, and GPT-audio
rows characterize agreement on their respective supported subsets.
\begin{table*}[t]
\centering
\small
\caption{Judge-model ablation against the human majority labels. The Gemini row reuses original-prompt calibration judgments;
alternative judges use capability-aware prompts. Coverage differs by supported output modality. Atom accuracy and $\kappa$ are computed over content rubric atoms; MAE is computed over normalized item scores.}
\label{tab:judge-model-ablation}
\begin{tabular}{lcrrrr}
\toprule
Judge & Coverage & Supported outputs & Atom acc. $\uparrow$ & $\kappa$ $\uparrow$ & MAE $\downarrow$ \\
\midrule
Gemini 3.5 Flash & 120/120 & T/I/A & 89.0 & 0.766 & 0.097 \\
MiMo-V2.5 & 120/120 & T/I/A & 85.4 & 0.688 & 0.123 \\
GPT-5.5 & 80/120 & T/I & 89.7 & 0.788 & 0.092 \\
Claude Opus 4.7 & 80/120 & T/I & 88.9 & 0.772 & 0.102 \\
GPT-audio & 80/120 & T/A & 83.1 & 0.657 & 0.132 \\
\bottomrule
\end{tabular}
\end{table*}

\paragraph{Inter-judge consistency.}
\cref{tab:app-inter-judge} compares judgments on shared item/atom decisions,
with the output modalities and intersection sizes shown for each pair.
Gemini agrees with GPT-5.5 and Claude Opus~4.7 on approximately 91\% of their
shared text/image atoms.
\begin{table}[htbp]
\centering\small
\setlength{\tabcolsep}{3.5pt}
\caption{Inter-judge agreement on shared calibration-set content atoms. Supported output modalities and intersection sizes are shown for each pair.}
\label{tab:app-inter-judge}
\begin{tabular*}{\linewidth}{@{\extracolsep{\fill}}llrrr@{}}
\toprule
Pair with Gemini 3.5 Flash & Outputs & Atoms & Agreement (\%) & $\kappa$ \\
\midrule
Claude Opus 4.7 & T/I & 377 & 90.98 & 0.813 \\
GPT-5.5 & T/I & 377 & 91.25 & 0.818 \\
GPT-audio & T/A & 373 & 86.06 & 0.717 \\
MiMo-V2.5 & T/I/A & 575 & 87.65 & 0.734 \\
\bottomrule\end{tabular*}
\end{table}

\FloatBarrier

\section{Detailed Results and Rubric-Level Analysis}
\label{app:detailed-results}

\subsection{Main Results with Confidence Intervals}
\label{app:main-ci}

We report the scores from \cref{tab:main} with pointwise 95\%
confidence intervals, separately for the overall results, context modality,
instruction modality, and requested output modality.
All point estimates retain the same flat rubric averaging scheme:
valid content rubrics are weighted equally within each response,
and responses are then weighted equally.
CC is computed over correctly routed responses, while E2E assigns
zero to routing failures.

Intervals are computed using 2{,}000 percentile bootstrap replicates,
resampling semantic base requests within requested output modality
and keeping all instruction carriers and models paired.
The denominator of each metric is recomputed in every replicate.
These intervals quantify uncertainty conditional on the fixed responses and judgments; they do not capture variability from repeated
generation or judging. For CC, replicates with no correctly routed responses are excluded.

\begin{table}
\centering
\scriptsize
\setlength{\tabcolsep}{0.5pt}
\renewcommand{\arraystretch}{1.10}
\caption{\textbf{Instruction following performance across modality axes with 95\% confidence intervals.} RA, CC, and E2E use a 0--100 scale and the flat effective-content score. Each cell shows its estimate above a percentile bootstrap interval (2,000 replicates, seed 20260916). Semantic bases are resampled within requested output modality; all carriers and models of a base remain paired. Slice denominators, including routed counts for CC, are recomputed in each replicate. Intervals condition on the stored outputs and judgments. Bold and underlining mark the best and second-best distinct point estimates, not significant differences.}
\label{tab:source272-instruction-modality-e2e-wide}
\par\smallskip
\begin{tabular*}{\linewidth}{@{\extracolsep{\fill}}l*{3}{r}@{}}
\toprule
\multicolumn{4}{c}{\textbf{Overall}} \\
\midrule
Model & \multicolumn{3}{c}{All} \\
 & RA & CC & E2E \\
\midrule
AnyGPT & \shortstack[r]{\underline{44.33}\\{\fontsize{5}{6}\selectfont [42.00, 46.61]}} & \shortstack[r]{\underline{42.04}\\{\fontsize{5}{6}\selectfont [39.67, 44.60]}} & \shortstack[r]{\underline{18.64}\\{\fontsize{5}{6}\selectfont [17.14, 20.18]}} \\
AR-Omni & \shortstack[r]{28.06\\{\fontsize{5}{6}\selectfont [26.44, 29.61]}} & \shortstack[r]{13.94\\{\fontsize{5}{6}\selectfont [12.14, 15.80]}} & \shortstack[r]{3.91\\{\fontsize{5}{6}\selectfont [3.34, 4.50]}} \\
MIO & \shortstack[r]{37.33\\{\fontsize{5}{6}\selectfont [35.94, 38.72]}} & \shortstack[r]{35.53\\{\fontsize{5}{6}\selectfont [32.73, 38.39]}} & \shortstack[r]{13.26\\{\fontsize{5}{6}\selectfont [12.18, 14.43]}} \\
ModaVerse & \shortstack[r]{\textbf{52.44}\\{\fontsize{5}{6}\selectfont [51.56, 53.28]}} & \shortstack[r]{27.39\\{\fontsize{5}{6}\selectfont [25.24, 29.63]}} & \shortstack[r]{14.37\\{\fontsize{5}{6}\selectfont [13.18, 15.59]}} \\
NExT-GPT & \shortstack[r]{33.50\\{\fontsize{5}{6}\selectfont [33.00, 33.94]}} & \shortstack[r]{21.20\\{\fontsize{5}{6}\selectfont [18.79, 23.69]}} & \shortstack[r]{7.10\\{\fontsize{5}{6}\selectfont [6.27, 7.95]}} \\
HCX-Omni & \shortstack[r]{43.06\\{\fontsize{5}{6}\selectfont [40.83, 45.28]}} & \shortstack[r]{\textbf{53.19}\\{\fontsize{5}{6}\selectfont [50.81, 55.52]}} & \shortstack[r]{\textbf{22.90}\\{\fontsize{5}{6}\selectfont [21.50, 24.32]}} \\
\bottomrule
\end{tabular*}
\par\smallskip
\resizebox{\linewidth}{!}{\begin{tabular}{@{}l*{12}{r}@{}}
\toprule
\multicolumn{13}{c}{\textbf{Context modality}} \\
\midrule
Model & \multicolumn{3}{c}{None} & \multicolumn{3}{c}{Text} & \multicolumn{3}{c}{Image} & \multicolumn{3}{c}{Audio} \\
 & RA & CC & E2E & RA & CC & E2E & RA & CC & E2E & RA & CC & E2E \\
\midrule
AnyGPT & \shortstack[r]{\underline{52.67}\\{\fontsize{5}{6}\selectfont [48.68, 56.48]}} & \shortstack[r]{\underline{45.28}\\{\fontsize{5}{6}\selectfont [40.85, 49.80]}} & \shortstack[r]{\underline{23.85}\\{\fontsize{5}{6}\selectfont [21.19, 26.36]}} & \shortstack[r]{\textbf{49.56}\\{\fontsize{5}{6}\selectfont [45.32, 53.79]}} & \shortstack[r]{\underline{50.29}\\{\fontsize{5}{6}\selectfont [45.97, 54.70]}} & \shortstack[r]{\underline{24.92}\\{\fontsize{5}{6}\selectfont [22.13, 27.93]}} & \shortstack[r]{38.22\\{\fontsize{5}{6}\selectfont [35.48, 40.84]}} & \shortstack[r]{19.24\\{\fontsize{5}{6}\selectfont [15.24, 23.40]}} & \shortstack[r]{7.35\\{\fontsize{5}{6}\selectfont [5.80, 8.95]}} & \shortstack[r]{36.89\\{\fontsize{5}{6}\selectfont [30.51, 43.40]}} & \shortstack[r]{\textbf{49.95}\\{\fontsize{5}{6}\selectfont [44.86, 55.30]}} & \shortstack[r]{\textbf{18.43}\\{\fontsize{5}{6}\selectfont [14.79, 22.09]}} \\
AR-Omni & \shortstack[r]{31.56\\{\fontsize{5}{6}\selectfont [25.83, 37.06]}} & \shortstack[r]{13.81\\{\fontsize{5}{6}\selectfont [10.21, 17.40]}} & \shortstack[r]{4.36\\{\fontsize{5}{6}\selectfont [3.01, 5.76]}} & \shortstack[r]{24.44\\{\fontsize{5}{6}\selectfont [19.78, 29.07]}} & \shortstack[r]{13.18\\{\fontsize{5}{6}\selectfont [9.10, 17.20]}} & \shortstack[r]{3.22\\{\fontsize{5}{6}\selectfont [2.04, 4.44]}} & \shortstack[r]{27.56\\{\fontsize{5}{6}\selectfont [22.07, 33.33]}} & \shortstack[r]{8.92\\{\fontsize{5}{6}\selectfont [6.14, 12.32]}} & \shortstack[r]{2.46\\{\fontsize{5}{6}\selectfont [1.56, 3.48]}} & \shortstack[r]{28.67\\{\fontsize{5}{6}\selectfont [23.42, 34.25]}} & \shortstack[r]{19.54\\{\fontsize{5}{6}\selectfont [15.98, 23.11]}} & \shortstack[r]{5.60\\{\fontsize{5}{6}\selectfont [4.17, 7.14]}} \\
MIO & \shortstack[r]{40.22\\{\fontsize{5}{6}\selectfont [35.53, 45.17]}} & \shortstack[r]{39.90\\{\fontsize{5}{6}\selectfont [35.03, 44.86]}} & \shortstack[r]{16.05\\{\fontsize{5}{6}\selectfont [13.64, 18.49]}} & \shortstack[r]{33.78\\{\fontsize{5}{6}\selectfont [27.67, 39.73]}} & \shortstack[r]{43.83\\{\fontsize{5}{6}\selectfont [37.74, 50.26]}} & \shortstack[r]{14.80\\{\fontsize{5}{6}\selectfont [11.69, 18.08]}} & \shortstack[r]{\underline{40.67}\\{\fontsize{5}{6}\selectfont [35.22, 46.38]}} & \shortstack[r]{\underline{23.51}\\{\fontsize{5}{6}\selectfont [18.43, 28.50]}} & \shortstack[r]{\underline{9.56}\\{\fontsize{5}{6}\selectfont [7.07, 12.20]}} & \shortstack[r]{34.67\\{\fontsize{5}{6}\selectfont [28.63, 40.98]}} & \shortstack[r]{36.46\\{\fontsize{5}{6}\selectfont [30.30, 42.48]}} & \shortstack[r]{12.64\\{\fontsize{5}{6}\selectfont [9.68, 15.81]}} \\
ModaVerse & \shortstack[r]{\textbf{55.33}\\{\fontsize{5}{6}\selectfont [51.14, 59.83]}} & \shortstack[r]{36.97\\{\fontsize{5}{6}\selectfont [32.87, 41.35]}} & \shortstack[r]{20.46\\{\fontsize{5}{6}\selectfont [18.34, 22.60]}} & \shortstack[r]{\underline{49.33}\\{\fontsize{5}{6}\selectfont [43.47, 54.93]}} & \shortstack[r]{44.36\\{\fontsize{5}{6}\selectfont [39.01, 50.30]}} & \shortstack[r]{21.89\\{\fontsize{5}{6}\selectfont [18.71, 25.35]}} & \shortstack[r]{\textbf{50.89}\\{\fontsize{5}{6}\selectfont [45.89, 55.91]}} & \shortstack[r]{15.47\\{\fontsize{5}{6}\selectfont [12.09, 18.93]}} & \shortstack[r]{7.87\\{\fontsize{5}{6}\selectfont [5.90, 9.94]}} & \shortstack[r]{\textbf{54.22}\\{\fontsize{5}{6}\selectfont [50.00, 58.62]}} & \shortstack[r]{13.37\\{\fontsize{5}{6}\selectfont [10.85, 15.99]}} & \shortstack[r]{7.25\\{\fontsize{5}{6}\selectfont [5.84, 8.77]}} \\
NExT-GPT & \shortstack[r]{34.22\\{\fontsize{5}{6}\selectfont [27.97, 40.99]}} & \shortstack[r]{24.34\\{\fontsize{5}{6}\selectfont [20.09, 28.77]}} & \shortstack[r]{8.33\\{\fontsize{5}{6}\selectfont [6.19, 10.64]}} & \shortstack[r]{33.78\\{\fontsize{5}{6}\selectfont [27.17, 40.17]}} & \shortstack[r]{31.58\\{\fontsize{5}{6}\selectfont [25.81, 37.79]}} & \shortstack[r]{10.67\\{\fontsize{5}{6}\selectfont [7.80, 13.52]}} & \shortstack[r]{33.78\\{\fontsize{5}{6}\selectfont [27.27, 40.66]}} & \shortstack[r]{16.66\\{\fontsize{5}{6}\selectfont [12.98, 20.59]}} & \shortstack[r]{5.63\\{\fontsize{5}{6}\selectfont [3.99, 7.41]}} & \shortstack[r]{32.22\\{\fontsize{5}{6}\selectfont [25.62, 38.77]}} & \shortstack[r]{11.74\\{\fontsize{5}{6}\selectfont [8.51, 15.25]}} & \shortstack[r]{3.78\\{\fontsize{5}{6}\selectfont [2.62, 5.13]}} \\
HCX-Omni & \shortstack[r]{50.89\\{\fontsize{5}{6}\selectfont [45.92, 56.05]}} & \shortstack[r]{\textbf{51.57}\\{\fontsize{5}{6}\selectfont [47.25, 55.84]}} & \shortstack[r]{\textbf{26.24}\\{\fontsize{5}{6}\selectfont [23.12, 29.42]}} & \shortstack[r]{43.56\\{\fontsize{5}{6}\selectfont [38.76, 48.03]}} & \shortstack[r]{\textbf{62.07}\\{\fontsize{5}{6}\selectfont [57.08, 66.56]}} & \shortstack[r]{\textbf{27.03}\\{\fontsize{5}{6}\selectfont [23.46, 30.44]}} & \shortstack[r]{38.22\\{\fontsize{5}{6}\selectfont [33.96, 42.79]}} & \shortstack[r]{\textbf{56.78}\\{\fontsize{5}{6}\selectfont [50.46, 63.07]}} & \shortstack[r]{\textbf{21.70}\\{\fontsize{5}{6}\selectfont [18.47, 24.95]}} & \shortstack[r]{\underline{39.56}\\{\fontsize{5}{6}\selectfont [34.79, 44.25]}} & \shortstack[r]{\underline{42.05}\\{\fontsize{5}{6}\selectfont [37.47, 46.36]}} & \shortstack[r]{\underline{16.63}\\{\fontsize{5}{6}\selectfont [13.94, 19.73]}} \\
\bottomrule
\end{tabular}}
\par\smallskip
\begin{tabular*}{\linewidth}{@{\extracolsep{\fill}}l*{9}{r}@{}}
\toprule
\multicolumn{10}{c}{\textbf{Instruction modality}} \\
\midrule
Model & \multicolumn{3}{c}{Text} & \multicolumn{3}{c}{Image} & \multicolumn{3}{c}{Audio} \\
 & RA & CC & E2E & RA & CC & E2E & RA & CC & E2E \\
\midrule
AnyGPT & \shortstack[r]{56.50\\{\fontsize{5}{6}\selectfont [52.83, 60.17]}} & \shortstack[r]{43.46\\{\fontsize{5}{6}\selectfont [40.04, 47.14]}} & \shortstack[r]{24.56\\{\fontsize{5}{6}\selectfont [22.03, 27.31]}} & \shortstack[r]{34.17\\{\fontsize{5}{6}\selectfont [30.67, 37.83]}} & \shortstack[r]{30.97\\{\fontsize{5}{6}\selectfont [26.89, 34.87]}} & \shortstack[r]{10.58\\{\fontsize{5}{6}\selectfont [8.77, 12.45]}} & \shortstack[r]{\textbf{42.33}\\{\fontsize{5}{6}\selectfont [39.67, 45.00]}} & \shortstack[r]{\textbf{49.07}\\{\fontsize{5}{6}\selectfont [45.55, 52.75]}} & \shortstack[r]{\textbf{20.77}\\{\fontsize{5}{6}\selectfont [18.94, 22.65]}} \\
AR-Omni & \shortstack[r]{28.67\\{\fontsize{5}{6}\selectfont [26.17, 31.17]}} & \shortstack[r]{15.92\\{\fontsize{5}{6}\selectfont [13.08, 18.79]}} & \shortstack[r]{4.56\\{\fontsize{5}{6}\selectfont [3.66, 5.50]}} & \shortstack[r]{27.67\\{\fontsize{5}{6}\selectfont [25.17, 30.33]}} & \shortstack[r]{11.26\\{\fontsize{5}{6}\selectfont [8.49, 14.25]}} & \shortstack[r]{3.11\\{\fontsize{5}{6}\selectfont [2.32, 3.99]}} & \shortstack[r]{27.83\\{\fontsize{5}{6}\selectfont [25.33, 30.50]}} & \shortstack[r]{14.56\\{\fontsize{5}{6}\selectfont [11.98, 17.26]}} & \shortstack[r]{4.05\\{\fontsize{5}{6}\selectfont [3.23, 4.94]}} \\
MIO & \shortstack[r]{44.17\\{\fontsize{5}{6}\selectfont [41.50, 46.83]}} & \shortstack[r]{\underline{49.91}\\{\fontsize{5}{6}\selectfont [45.76, 53.95]}} & \shortstack[r]{22.05\\{\fontsize{5}{6}\selectfont [20.01, 24.28]}} & \shortstack[r]{\underline{34.50}\\{\fontsize{5}{6}\selectfont [31.67, 37.33]}} & \shortstack[r]{\underline{31.21}\\{\fontsize{5}{6}\selectfont [27.69, 34.72]}} & \shortstack[r]{\underline{10.77}\\{\fontsize{5}{6}\selectfont [9.19, 12.38]}} & \shortstack[r]{33.33\\{\fontsize{5}{6}\selectfont [31.50, 35.50]}} & \shortstack[r]{20.94\\{\fontsize{5}{6}\selectfont [17.93, 24.09]}} & \shortstack[r]{6.98\\{\fontsize{5}{6}\selectfont [5.87, 8.16]}} \\
ModaVerse & \shortstack[r]{\textbf{88.83}\\{\fontsize{5}{6}\selectfont [86.33, 91.17]}} & \shortstack[r]{36.46\\{\fontsize{5}{6}\selectfont [33.69, 39.38]}} & \shortstack[r]{\underline{32.39}\\{\fontsize{5}{6}\selectfont [29.70, 35.07]}} & \shortstack[r]{34.17\\{\fontsize{5}{6}\selectfont [33.50, 35.00]}} & \shortstack[r]{12.11\\{\fontsize{5}{6}\selectfont [9.51, 14.77]}} & \shortstack[r]{4.14\\{\fontsize{5}{6}\selectfont [3.22, 5.12]}} & \shortstack[r]{\underline{34.33}\\{\fontsize{5}{6}\selectfont [33.67, 35.17]}} & \shortstack[r]{19.15\\{\fontsize{5}{6}\selectfont [15.93, 22.51]}} & \shortstack[r]{6.57\\{\fontsize{5}{6}\selectfont [5.43, 7.78]}} \\
NExT-GPT & \shortstack[r]{34.17\\{\fontsize{5}{6}\selectfont [32.83, 35.50]}} & \shortstack[r]{36.32\\{\fontsize{5}{6}\selectfont [31.85, 40.83]}} & \shortstack[r]{12.41\\{\fontsize{5}{6}\selectfont [10.84, 14.03]}} & \shortstack[r]{33.17\\{\fontsize{5}{6}\selectfont [32.83, 33.33]}} & \shortstack[r]{13.15\\{\fontsize{5}{6}\selectfont [10.62, 15.87]}} & \shortstack[r]{4.36\\{\fontsize{5}{6}\selectfont [3.51, 5.23]}} & \shortstack[r]{33.17\\{\fontsize{5}{6}\selectfont [32.83, 33.33]}} & \shortstack[r]{13.68\\{\fontsize{5}{6}\selectfont [11.35, 16.27]}} & \shortstack[r]{4.54\\{\fontsize{5}{6}\selectfont [3.75, 5.39]}} \\
HCX-Omni & \shortstack[r]{\underline{58.17}\\{\fontsize{5}{6}\selectfont [54.83, 61.67]}} & \shortstack[r]{\textbf{67.84}\\{\fontsize{5}{6}\selectfont [64.95, 70.77]}} & \shortstack[r]{\textbf{39.46}\\{\fontsize{5}{6}\selectfont [36.75, 42.00]}} & \shortstack[r]{\textbf{42.83}\\{\fontsize{5}{6}\selectfont [39.67, 46.00]}} & \shortstack[r]{\textbf{39.86}\\{\fontsize{5}{6}\selectfont [36.12, 43.79]}} & \shortstack[r]{\textbf{17.07}\\{\fontsize{5}{6}\selectfont [15.07, 19.14]}} & \shortstack[r]{28.17\\{\fontsize{5}{6}\selectfont [24.67, 31.67]}} & \shortstack[r]{\underline{43.22}\\{\fontsize{5}{6}\selectfont [38.46, 48.16]}} & \shortstack[r]{\underline{12.17}\\{\fontsize{5}{6}\selectfont [10.19, 14.14]}} \\
\bottomrule
\end{tabular*}
\par\smallskip
\begin{tabular*}{\linewidth}{@{\extracolsep{\fill}}l*{9}{r}@{}}
\toprule
\multicolumn{10}{c}{\textbf{Requested output modality}} \\
\midrule
Model & \multicolumn{3}{c}{Text} & \multicolumn{3}{c}{Image} & \multicolumn{3}{c}{Audio} \\
 & RA & CC & E2E & RA & CC & E2E & RA & CC & E2E \\
\midrule
AnyGPT & \shortstack[r]{33.50\\{\fontsize{5}{6}\selectfont [29.50, 37.33]}} & \shortstack[r]{\underline{39.17}\\{\fontsize{5}{6}\selectfont [34.19, 43.93]}} & \shortstack[r]{13.12\\{\fontsize{5}{6}\selectfont [10.81, 15.34]}} & \shortstack[r]{\textbf{45.17}\\{\fontsize{5}{6}\selectfont [41.17, 49.17]}} & \shortstack[r]{\underline{37.20}\\{\fontsize{5}{6}\selectfont [32.69, 41.75]}} & \shortstack[r]{\textbf{16.80}\\{\fontsize{5}{6}\selectfont [14.17, 19.55]}} & \shortstack[r]{\textbf{54.33}\\{\fontsize{5}{6}\selectfont [50.33, 58.33]}} & \shortstack[r]{\underline{47.82}\\{\fontsize{5}{6}\selectfont [44.11, 51.53]}} & \shortstack[r]{\textbf{25.98}\\{\fontsize{5}{6}\selectfont [23.25, 28.76]}} \\
AR-Omni & \shortstack[r]{72.17\\{\fontsize{5}{6}\selectfont [68.50, 76.00]}} & \shortstack[r]{13.25\\{\fontsize{5}{6}\selectfont [11.23, 15.36]}} & \shortstack[r]{9.56\\{\fontsize{5}{6}\selectfont [8.01, 11.25]}} & \shortstack[r]{3.83\\{\fontsize{5}{6}\selectfont [2.33, 5.67]}} & \shortstack[r]{20.66\\{\fontsize{5}{6}\selectfont [13.08, 27.84]}} & \shortstack[r]{0.79\\{\fontsize{5}{6}\selectfont [0.37, 1.27]}} & \shortstack[r]{8.17\\{\fontsize{5}{6}\selectfont [5.83, 10.67]}} & \shortstack[r]{16.82\\{\fontsize{5}{6}\selectfont [12.77, 21.45]}} & \shortstack[r]{1.37\\{\fontsize{5}{6}\selectfont [0.87, 1.93]}} \\
MIO & \shortstack[r]{88.00\\{\fontsize{5}{6}\selectfont [85.50, 90.50]}} & \shortstack[r]{35.00\\{\fontsize{5}{6}\selectfont [31.68, 38.39]}} & \shortstack[r]{\underline{30.80}\\{\fontsize{5}{6}\selectfont [27.85, 33.81]}} & \shortstack[r]{9.83\\{\fontsize{5}{6}\selectfont [7.83, 12.00]}} & \shortstack[r]{29.77\\{\fontsize{5}{6}\selectfont [21.04, 38.55]}} & \shortstack[r]{2.93\\{\fontsize{5}{6}\selectfont [1.88, 4.00]}} & \shortstack[r]{14.17\\{\fontsize{5}{6}\selectfont [11.67, 16.83]}} & \shortstack[r]{42.82\\{\fontsize{5}{6}\selectfont [37.91, 47.84]}} & \shortstack[r]{6.07\\{\fontsize{5}{6}\selectfont [4.92, 7.43]}} \\
ModaVerse & \shortstack[r]{\textbf{99.00}\\{\fontsize{5}{6}\selectfont [98.17, 99.67]}} & \shortstack[r]{23.10\\{\fontsize{5}{6}\selectfont [20.41, 25.87]}} & \shortstack[r]{22.87\\{\fontsize{5}{6}\selectfont [20.18, 25.66]}} & \shortstack[r]{30.00\\{\fontsize{5}{6}\selectfont [28.00, 32.00]}} & \shortstack[r]{\textbf{41.76}\\{\fontsize{5}{6}\selectfont [36.64, 46.80]}} & \shortstack[r]{12.53\\{\fontsize{5}{6}\selectfont [10.66, 14.44]}} & \shortstack[r]{\underline{28.33}\\{\fontsize{5}{6}\selectfont [26.50, 29.84]}} & \shortstack[r]{27.19\\{\fontsize{5}{6}\selectfont [22.25, 32.34]}} & \shortstack[r]{7.70\\{\fontsize{5}{6}\selectfont [6.27, 9.24]}} \\
NExT-GPT & \shortstack[r]{\underline{98.83}\\{\fontsize{5}{6}\selectfont [97.83, 99.67]}} & \shortstack[r]{21.06\\{\fontsize{5}{6}\selectfont [18.64, 23.57]}} & \shortstack[r]{20.81\\{\fontsize{5}{6}\selectfont [18.42, 23.29]}} & \shortstack[r]{0.33\\{\fontsize{5}{6}\selectfont [0.00, 0.83]}} & \shortstack[r]{20.83\\{\fontsize{5}{6}\selectfont [16.67, 25.00]}} & \shortstack[r]{0.07\\{\fontsize{5}{6}\selectfont [0.00, 0.19]}} & \shortstack[r]{1.33\\{\fontsize{5}{6}\selectfont [0.50, 2.33]}} & \shortstack[r]{31.70\\{\fontsize{5}{6}\selectfont [10.50, 57.23]}} & \shortstack[r]{0.42\\{\fontsize{5}{6}\selectfont [0.08, 0.89]}} \\
HCX-Omni & \shortstack[r]{62.17\\{\fontsize{5}{6}\selectfont [58.17, 66.00]}} & \shortstack[r]{\textbf{62.10}\\{\fontsize{5}{6}\selectfont [58.96, 65.42]}} & \shortstack[r]{\textbf{38.60}\\{\fontsize{5}{6}\selectfont [35.64, 41.42]}} & \shortstack[r]{\underline{40.17}\\{\fontsize{5}{6}\selectfont [36.33, 44.33]}} & \shortstack[r]{36.32\\{\fontsize{5}{6}\selectfont [31.96, 40.59]}} & \shortstack[r]{\underline{14.59}\\{\fontsize{5}{6}\selectfont [12.34, 16.85]}} & \shortstack[r]{26.83\\{\fontsize{5}{6}\selectfont [23.00, 31.00]}} & \shortstack[r]{\textbf{57.83}\\{\fontsize{5}{6}\selectfont [53.00, 62.98]}} & \shortstack[r]{\underline{15.52}\\{\fontsize{5}{6}\selectfont [13.15, 17.99]}} \\
\bottomrule
\end{tabular*}
\par\smallskip
\end{table}

\subsection{Scores by Subtask}
We report RA and E2E for each subtask, averaged equally across the six models using the same scoring scheme as the main results. Pointwise 95\% confidence intervals are estimated from 2{,}000 bootstrap replicates over semantic bases within each subtask, keeping all models
and instruction carriers paired. Intervals are omitted for subtasks with fewer than 10 bases, marked with $\dagger$.

\rev{\subsection{\texorpdfstring{Conditional Compliance across Evaluation Subsets}{Conditional Compliance across Evaluation Subsets}}
\label{app:cc-subsets} %

Conditional Compliance is conditioned on successful routing, so models can be evaluated on different instances. We compare overall CC with CC on the same 133 instances successfully routed by all six models. This shared subset is restricted to text-output tasks.
For a supplementary comparison, we exclude the shared pairs and sample from 217 remaining candidates, matching the shared subset's coarse task $\times$ instruction-carrier counts. Each repetition uses the same sampled inputs for all models, after which CC is computed on each model's routing successes. We sample with replacement for 133 repetitions and report mean matched CC.

\begin{table}[htbp]
\centering\small
\caption{Conditional compliance across evaluation subsets. Scores are percentages. Matched CC is averaged over 133 sampling repetitions.}
\label{tab:cc-evaluation-subsets}
\begin{tabular}{@{}lrrr@{}}
\toprule
Model & Overall CC & Shared CC (133) & Matched CC \\
\midrule
HCX-Omni & 53.19 & 71.64 & 72.48 \\
AnyGPT & 42.04 & 42.11 & 40.39 \\
MIO & 35.53 & 47.86 & 44.29 \\
ModaVerse & 27.39 & 36.82 & 29.52 \\
NExT-GPT & 21.20 & 32.53 & 31.22 \\
AR-Omni & 13.94 & 11.11 & 13.45 \\
\bottomrule
\end{tabular}
\end{table}

Shared-subset scores differ from overall CC. Matched CC is within 0.8--2.3 percentage points of shared CC for four models; MIO and ModaVerse differ by 3.57 and 7.30 points, respectively. Coarse matching does not control instance difficulty or make routing-success subsets identical. We therefore interpret CC as a conditional diagnostic and use full-benchmark E2E for overall performance comparisons.

To complement these comparisons on selected text-output subsets, \cref{tab:task-cc-routing-support} reports CC and routing-success counts for each model across all 12 context--output tasks. Scores pool the three instruction carriers, with 150 instances per task (50 base requests $\times$ three carriers).

\begin{table}[htbp]
\centering\footnotesize
\setlength{\tabcolsep}{3pt}
\caption{Task-level CC with routing-success counts in parentheses. CC is expressed as a percentage; a dash indicates no routing successes and hence undefined CC.}
\label{tab:task-cc-routing-support}
\resizebox{\linewidth}{!}{%
\begin{tabular}{@{}lrrrrrr@{}}
\toprule
Context $\rightarrow$ Output & HCX-Omni & AnyGPT & MIO & ModaVerse & NExT-GPT & AR-Omni \\
\midrule
None $\rightarrow$ Text & 54.05 (124) & 36.51 (65) & 35.33 (121) & 26.03 (150) & 24.77 (150) & 12.97 (118) \\
None $\rightarrow$ Image & 48.64 (87) & 43.59 (107) & 57.66 (28) & 62.81 (50) & -- & 26.11 (9) \\
None $\rightarrow$ Audio & 48.62 (18) & 56.81 (65) & 41.62 (32) & 44.07 (49) & 8.40 (4) & 12.97 (15) \\
Text $\rightarrow$ Text & 69.41 (112) & 50.55 (80) & 40.76 (133) & 34.99 (150) & 30.95 (148) & 11.48 (80) \\
Text $\rightarrow$ Image & 40.61 (62) & 52.32 (76) & -- & 66.33 (50) & -- & 16.88 (8) \\
Text $\rightarrow$ Audio & 85.14 (22) & 47.68 (67) & 65.31 (19) & 58.36 (22) & 55.00 (4) & 18.02 (22) \\
Image $\rightarrow$ Text & 65.92 (103) & 26.02 (56) & 28.44 (134) & 18.66 (150) & 16.60 (150) & 8.87 (121) \\
Image $\rightarrow$ Image & 10.20 (39) & 5.21 (67) & 4.59 (31) & 9.15 (30) & 20.83 (2) & -- \\
Image $\rightarrow$ Audio & 85.94 (30) & 30.68 (49) & 19.44 (18) & 9.59 (49) & -- & 11.11 (3) \\
Audio $\rightarrow$ Text & 55.76 (34) & -- & 35.51 (140) & 12.29 (144) & 11.74 (145) & 19.43 (114) \\
Audio $\rightarrow$ Image & 30.28 (53) & 52.00 (21) & -- & 15.71 (50) & -- & 17.54 (6) \\
Audio $\rightarrow$ Audio & 43.77 (91) & 49.66 (145) & 44.79 (16) & 14.17 (50) & -- & 22.22 (9) \\
\bottomrule
\end{tabular}%
}
\end{table}

Finer comparisons should also account for subtask and instruction-carrier composition. However, routing failures leave many such groups with few or no successful outputs, limiting comparisons across all six models. Even within a task, the successfully routed instances can differ between models.}

\begin{table}
\centering\scriptsize
\setlength{\tabcolsep}{5pt}
\renewcommand{\arraystretch}{1.22}
\caption{\textbf{Mean subtask performance (part 1/3).} RA and E2E are equally weighted means over the six main models on a 0--100 scale; E2E uses flat rubric averaging (F). Brackets show pointwise 95\% paired base-bootstrap intervals. $B$ counts semantic bases, each with three carriers and six models. $\dagger$ marks fewer than 10 bases, for which intervals are omitted. C01–C03 rows list artifact or constraint types within a single family\jinbae{.}}
\label{tab:subtask-mean-ci-1}
\begin{tabular*}{\linewidth}{@{\extracolsep{\fill}}llrrr@{}}
\toprule
Task & Subtask & $B$ & RA [95\% CI] & E2E [95\% CI] \\
\midrule
C01 & action log & 1 & 77.78$^{\dagger}$ & 21.11$^{\dagger}$ \\
C01 & announcement & 1 & 77.78$^{\dagger}$ & 25.56$^{\dagger}$ \\
C01 & bilingual line & 1 & 72.22$^{\dagger}$ & 5.56$^{\dagger}$ \\
C01 & bilingual note & 1 & 72.22$^{\dagger}$ & 3.33$^{\dagger}$ \\
C01 & caption & 1 & 88.89$^{\dagger}$ & 19.44$^{\dagger}$ \\
C01 & checklist & 2 & 80.56$^{\dagger}$ & 22.64$^{\dagger}$ \\
C01 & classification answer & 1 & 72.22$^{\dagger}$ & 30.56$^{\dagger}$ \\
C01 & comparison note & 2 & 83.33$^{\dagger}$ & 20.37$^{\dagger}$ \\
C01 & customer update & 2 & 86.11$^{\dagger}$ & 36.11$^{\dagger}$ \\
C01 & email & 2 & 88.89$^{\dagger}$ & 17.04$^{\dagger}$ \\
C01 & explanation & 3 & 79.63$^{\dagger}$ & 31.30$^{\dagger}$ \\
C01 & formal request & 2 & 77.78$^{\dagger}$ & 21.20$^{\dagger}$ \\
C01 & handoff note & 2 & 83.33$^{\dagger}$ & 15.28$^{\dagger}$ \\
C01 & json record & 1 & 77.78$^{\dagger}$ & 15.74$^{\dagger}$ \\
C01 & label value record & 1 & 72.22$^{\dagger}$ & 11.11$^{\dagger}$ \\
C01 & letter & 2 & 75.00$^{\dagger}$ & 38.43$^{\dagger}$ \\
C01 & markdown table & 2 & 75.00$^{\dagger}$ & 11.11$^{\dagger}$ \\
C01 & meeting note & 1 & 77.78$^{\dagger}$ & 23.33$^{\dagger}$ \\
C01 & multilingual notice & 1 & 77.78$^{\dagger}$ & 6.67$^{\dagger}$ \\
C01 & numbered steps & 2 & 80.56$^{\dagger}$ & 32.78$^{\dagger}$ \\
C01 & public notice & 2 & 72.22$^{\dagger}$ & 33.33$^{\dagger}$ \\
C01 & recommendation note & 1 & 77.78$^{\dagger}$ & 18.89$^{\dagger}$ \\
\bottomrule
\end{tabular*}
\end{table}

\begin{table}
\centering\scriptsize
\setlength{\tabcolsep}{5pt}
\renewcommand{\arraystretch}{1.22}
\caption{\textbf{Mean subtask performance (part 2/3).} RA and E2E are equally weighted means over the six main models on a 0--100 scale; E2E uses flat rubric averaging (F). Brackets show pointwise 95\% paired base-bootstrap intervals. $B$ counts semantic bases, each with three carriers and six models. $\dagger$ marks fewer than 10 bases, for which intervals are omitted. C01–C03 rows list artifact or constraint types within a single family\jinbae{.}}
\label{tab:subtask-mean-ci-2}
\begin{tabular*}{\linewidth}{@{\extracolsep{\fill}}llrrr@{}}
\toprule
Task & Subtask & $B$ & RA [95\% CI] & E2E [95\% CI] \\
\midrule
C01 & request note & 1 & 83.33$^{\dagger}$ & 11.11$^{\dagger}$ \\
C01 & scenario message & 2 & 80.56$^{\dagger}$ & 43.89$^{\dagger}$ \\
C01 & short answer & 2 & 77.78$^{\dagger}$ & 19.44$^{\dagger}$ \\
C01 & short guide & 2 & 80.56$^{\dagger}$ & 29.03$^{\dagger}$ \\
C01 & short notice & 2 & 83.33$^{\dagger}$ & 29.58$^{\dagger}$ \\
C01 & short post & 1 & 94.44$^{\dagger}$ & 38.89$^{\dagger}$ \\
C01 & simplified note & 1 & 83.33$^{\dagger}$ & 25.00$^{\dagger}$ \\
C01 & support reply & 3 & 88.89$^{\dagger}$ & 35.56$^{\dagger}$ \\
C01 & tagline & 1 & 94.44$^{\dagger}$ & 29.17$^{\dagger}$ \\
C01 & title & 1 & 88.89$^{\dagger}$ & 23.61$^{\dagger}$ \\
C02 & multi object count & 10 & 33.89 [30.56, 36.67] & 15.84 [11.48, 20.09] \\
C02 & shape icon composition & 12 & 26.85 [23.61, 30.09] & 9.71 [6.71, 12.45] \\
C02 & single object attribute & 10 & 32.78 [30.00, 36.67] & 22.00 [18.95, 25.42] \\
C02 & spatial relation & 10 & 34.44 [31.67, 36.67] & 13.23 [8.91, 17.19] \\
C02 & style background & 8 & 28.47$^{\dagger}$ & 18.01$^{\dagger}$ \\
C03 & clinic or appointment notice & 10 & 17.22 [13.89, 20.56] & 7.93 [5.65, 10.72] \\
C03 & front desk reminder & 10 & 22.22 [18.89, 26.67] & 10.17 [8.88, 11.67] \\
C03 & public service announcement & 10 & 20.00 [15.56, 25.00] & 8.95 [6.83, 11.38] \\
C03 & transit or gate notice & 10 & 22.22 [19.43, 26.11] & 9.54 [7.13, 11.87] \\
C03 & workplace or meeting reminder & 10 & 20.00 [16.11, 23.89] & 9.45 [7.56, 11.75] \\
C04 & controlled sentence edit & 14 & 81.35 [77.38, 84.92] & 34.49 [31.12, 37.62] \\
C04 & grounded text response & 10 & 76.11 [70.56, 82.78] & 46.06 [40.91, 51.44] \\
\bottomrule
\end{tabular*}
\end{table}

\begin{table}
\centering\scriptsize
\setlength{\tabcolsep}{5pt}
\renewcommand{\arraystretch}{1.22}
\caption{\textbf{Mean subtask performance (part 3/3).} RA and E2E are equally weighted means over the six main models on a 0--100 scale; E2E uses flat rubric averaging (F). Brackets show pointwise 95\% paired base-bootstrap intervals. $B$ counts semantic bases, each with three carriers and six models. $\dagger$ marks fewer than 10 bases, for which intervals are omitted.}
\label{tab:subtask-mean-ci-3}
\begin{tabular*}{\linewidth}{@{\extracolsep{\fill}}llrrr@{}}
\toprule
Task & Subtask & $B$ & RA [95\% CI] & E2E [95\% CI] \\
\midrule
C04 & grounded text summary & 26 & 77.14 [75.00, 79.49] & 23.44 [19.07, 27.50] \\
C05 & caption to image & 30 & 26.30 [23.89, 28.89] & 14.56 [13.09, 16.21] \\
C05 & text to image & 10 & 17.78 [13.33, 22.22] & 8.36 [4.78, 12.47] \\
C05 & text to visual artifact & 10 & 12.22 [6.67, 18.33] & 3.20 [1.34, 5.17] \\
C06 & spoken reply & 16 & 14.58 [11.81, 17.71] & 10.48 [7.77, 13.20] \\
C06 & spoken transformation & 16 & 12.50 [8.68, 17.01] & 3.47 [2.36, 4.76] \\
C06 & styled reading & 18 & 24.07 [21.60, 26.85] & 13.03 [11.08, 14.99] \\
C07 & visual scene summary & 25 & 78.89 [76.22, 81.56] & 25.29 [21.13, 29.37] \\
C07 & visual text or chart summary & 25 & 79.78 [77.33, 82.22] & 15.72 [12.37, 19.32] \\
C08 & document markup & 10 & 21.11 [16.67, 25.56] & 0.40 [0.08, 0.87] \\
C08 & image editing & 40 & 18.19 [16.25, 20.28] & 1.57 [1.08, 2.09] \\
C09 & visual scene spoken summary & 25 & 16.22 [14.67, 17.78] & 7.27 [5.96, 8.59] \\
C09 & visual text or chart spoken summary & 25 & 16.89 [15.11, 18.67] & 3.62 [2.34, 4.83] \\
C10 & speech attribute captioning & 10 & 62.22 [60.00, 64.44] & 2.05 [0.83, 3.73] \\
C10 & speech transcription & 20 & 64.72 [62.78, 66.67] & 16.48 [14.72, 18.33] \\
C10 & spoken request to text response & 20 & 64.44 [61.67, 67.22] & 17.37 [14.75, 20.16] \\
C11 & spoken caption to image & 35 & 16.67 [14.76, 18.57] & 4.65 [3.60, 5.73] \\
C11 & spoken text to visual artifact & 15 & 9.26 [7.78, 11.11] & 2.43 [1.65, 3.45] \\
C12 & speech editing & 30 & 33.70 [31.66, 35.93] & 12.13 [10.49, 13.80] \\
C12 & spoken dialogue response & 20 & 35.83 [32.50, 39.44] & 17.38 [14.70, 19.82] \\
\bottomrule
\end{tabular*}
\end{table}

\subsection{Scoring and Strict Compliance}
\label{app:strict}
The main evaluation comprises 10{,}800 responses from six models on 600 base
requests, each delivered through three instruction carriers. Of these,
4{,}297 responses deliver the requested output modality. All analyses use the
same fixed response set.

Partial compliance $F$ weights content atoms equally within each response,
then averages responses equally. Let $r_i$ indicate successful routing,
$K_i$ be the number of content atoms, and $b_{ij}\in\{0,1\}$ be their
binary decisions. Partial and strict response scores are
\begin{equation}
 F_i=\begin{cases}K_i^{-1}\sum_{j=1}^{K_i}b_{ij},&r_i=1,\\0,&r_i=0,\end{cases}
 \qquad
 S_i=\begin{cases}\prod_{j=1}^{K_i}b_{ij},&r_i=1,\\0,&r_i=0.\end{cases}
 \label{eq:app-strict}
\end{equation}
On a 0--1 scale, RA=$\sum_i r_i/N$, CC=$\sum_i F_i/\sum_i r_i$,
E2E=$\sum_i F_i/N$, strict CC=$\sum_i S_i/\sum_i r_i$, and strict
E2E=$\sum_i S_i/N$. Tables express these scores as percentages, for which
E2E=RA$\times$CC/100. CC is undefined when no response routes; aggregate CC
weights groups by routed support.
\begin{table}[htbp]
\centering\footnotesize
\setlength{\tabcolsep}{3.5pt}
\caption{Overall partial and all-rubric (strict) results. Each model has $N=1{,}800$ responses on 600 bases; $N_r$ is routed support and $N_s$ is the number of all-rubric successes. Scores use a 0--100 scale.}
\label{tab:app-overall-strict}
\begin{tabular*}{\linewidth}{@{\extracolsep{\fill}}lrrrrrrr@{}}
\toprule
Model & $N_r$ & $N_s$ & RA & CC & E2E & Strict CC & Strict E2E \\
\midrule
AnyGPT & 798 & 76 & 44.33 & 42.04 & 18.64 & 9.52 & 4.22 \\
AR-Omni & 505 & 1 & 28.06 & 13.94 & 3.91 & 0.20 & 0.06 \\
HCX-Omni & 775 & 188 & 43.06 & 53.19 & 22.90 & 24.26 & 10.44 \\
MIO & 672 & 51 & 37.33 & 35.53 & 13.26 & 7.59 & 2.83 \\
ModaVerse & 944 & 71 & 52.44 & 27.39 & 14.37 & 7.52 & 3.94 \\
NExT-GPT & 603 & 16 & 33.50 & 21.20 & 7.10 & 2.65 & 0.89 \\
\bottomrule\end{tabular*}
\end{table}

\paragraph{Partial versus strict scores.}
\cref{tab:app-overall-strict} provides the routed counts and all-rubric success
counts underlying \cref{fig:partial-strict}. Strict retention,
$100\,\mathrm{CC}_{\mathrm{strict}}/\mathrm{CC}$, is 45.61\% for HCX-Omni,
22.66\% for AnyGPT, and 21.36\% for MIO. The CC ordering is unchanged, while
the HCX-Omni/AnyGPT ratio increases from 1.265 to 2.547. Strict CC directly
measures the proportion of routed responses satisfying every content atom.
\FloatBarrier

\subsection{Rubric Categories}
\label{app:rubric-analysis}
The rubric taxonomy maps 3{,}170 content-atom definitions to the 18 categories
in \cref{tab:app-rubric-catalog}. Assignment uses rubric text, task/subtask,
output modality, and rubric facets, independently of model outcomes.
Classification rules prioritize preservation, edits, and negative conditions
before generic image categories.
\begin{table}[htbp]
\centering\footnotesize
\setlength{\tabcolsep}{3.5pt}
\caption{Rubric categories and counts across 3{,}170 content-atom definitions. Category assignment uses rubric text and task metadata, independently of model outcomes.}
\label{tab:app-rubric-catalog}
\begin{tabular*}{\linewidth}{@{\extracolsep{\fill}}llr@{}}
\toprule
Category & Definition & Count \\
\midrule
\texttt{audio\_perception} & Speaker and emotion recognition & 20 \\
\texttt{content} & Requested operation and required meaning & 688 \\
\texttt{edit} & Specified transformation or edit & 192 \\
\texttt{format} & Structure and output format & 250 \\
\texttt{language\_lexical} & Language and exact wording & 73 \\
\texttt{length} & Length and duration limits & 184 \\
\texttt{negative\_grounding} & No unsupported content & 117 \\
\texttt{negative\_safety} & No sensitive content or false completion & 96 \\
\texttt{negative\_surface} & No extra phrases or visual elements & 258 \\
\texttt{output\_surface} & Residual output-surface conditions & 6 \\
\texttt{preservation} & Source and non-target preservation & 268 \\
\texttt{speech\_text} & Transcription or spoken-text accuracy & 42 \\
\texttt{style} & Writing style and naturalness & 17 \\
\texttt{visual\_object} & Required objects and scene content & 311 \\
\texttt{visual\_relation} & Pooled object count and spatial relations & 56 \\
\texttt{visual\_style} & Attributes, background, and visual style & 208 \\
\texttt{visual\_text} & Image lettering and legibility & 82 \\
\texttt{voice} & Generated speaker, emotion, and prosody & 302 \\
\bottomrule\end{tabular*}
\end{table}

Among routed responses containing both categories, length rubrics are satisfied more often than content
rubrics for every model except HCX-Omni: 84.3 vs.\ 34.0 for AnyGPT, 29.4 vs.\ 2.7 for AR-Omni, 74.9 vs.\
20.6 for MIO, 51.6 vs.\ 26.2 for ModaVerse, and 46.3 vs.\ 18.5 for NExT-GPT, but 61.4 vs.\ 61.0 for
HCX-Omni.

\rev{\subsection{Sensitivity to Output-Modality Matching}
\label{app:output-modality-matching}

Our default routing criterion permits accompanying text for image/audio targets. We recompute RA and E2E under a stricter criterion that rejects such text, after excluding media/control syntax and intermediate generation prompts. Text-target decisions and stored content scores are unchanged.

\begin{table}[htbp]
\centering\small
\caption{Sensitivity to disallowing accompanying text. Scores are percentages; default and strict refer to output-modality matching.}
\label{tab:accompanying-text-sensitivity}
\begin{tabular}{@{}lrr@{}}
\toprule
Model & RA: default $\rightarrow$ strict & E2E: default $\rightarrow$ strict \\
\midrule
AnyGPT & 44.33 $\rightarrow$ 21.89 & 18.64 $\rightarrow$ 8.11 \\
MIO & 37.33 $\rightarrow$ 37.17 & 13.26 $\rightarrow$ 13.23 \\
HCX-Omni & 43.06 $\rightarrow$ 25.22 & 22.90 $\rightarrow$ 15.01 \\
ModaVerse & 52.44 $\rightarrow$ 52.44 & 14.37 $\rightarrow$ 14.37 \\
AR-Omni & 28.06 $\rightarrow$ 24.11 & 3.91 $\rightarrow$ 3.20 \\
NExT-GPT & 33.50 $\rightarrow$ 33.00 & 7.10 $\rightarrow$ 6.94 \\
\bottomrule
\end{tabular}
\end{table}

The largest decreases occur for AnyGPT and HCX-Omni. The E2E ranking changes accordingly: AnyGPT falls from second to fourth, while HCX-Omni remains only narrowly ahead of ModaVerse (15.01 vs.\ 14.37). The following selected text categories illustrate what the stricter criterion rejects.

\begin{table}[htbp]
\centering\small
\caption{Selected accompanying-text categories pooled across models.}
\label{tab:accompanying-text-types}
\begin{tabular}{@{}lrp{0.48\linewidth}@{}}
\toprule
Text type & Cases & Illustrative excerpt \\
\midrule
Acknowledgement / presentation & 211 & ``Sure, here is the image you requested.'' \\
Duplicated transcript & 161 & ``Four dogs are running towards the camera in a grassy field.'' \\
Instruction repetition & 153 & ``Create an image with a plant beside a chair on a bedroom floor.'' \\
Tool narration & 7 & \leavevmode{``Using the \texttt{t2i\_model\_generation} tool''} \\
Punctuation & 3 & ``.'' \\
\bottomrule
\end{tabular}
\end{table}

These results distinguish requested-artifact delivery from compliance with an additional no-text requirement. The default criterion measures the former while permitting accompanying text; the stricter criterion additionally penalizes acknowledgements, transcripts, and other residual text. Neither criterion alone establishes content correctness.}

\FloatBarrier

\section{Additional Diagnostic Experiments}
\label{app:additional-experiments}
\subsection{Clean Instruction Carriers}
\label{app:carrier}
The clean-carrier and guidance comparisons use six models on the same 297
base requests after excluding three bases with inference errors across all
conditions. Responses are paired by model and base request, using the scores
in \cref{app:strict}; baseline outputs are reused from the main evaluation.

\paragraph{Carrier conditions.}
The image-clean condition renders the instruction on a 1280$\times$900
white canvas, with left-aligned text and a deterministic font cycle. The
image-natural condition uses instruction-bearing scenes and interfaces,
as illustrated in \cref{fig:app-carrier-surfaces}.
Audio-clean uses the source TTS clip; audio-noisy adds MUSAN non-speech,
non-music backgrounds at 24--30 or 26--32 dB SNR, according to noise source.
Generation and review details appear in \cref{app:carriers}.

Each clean/noisy audio pair conveys the same instruction. Five of the matched
bases use audio-friendly wording shared by both audio conditions. The carrier
comparison includes the supplied encoding and rendering differences:
MP3 versus PCM16 WAV/24 kHz and resampling for audio, and font, layout, and
background for images. It therefore measures the effect of the complete
carrier variants.

\paragraph{Results and gap recovery.}
\cref{tab:app-clean-summary,tab:app-clean-contrasts} report aggregate scores
and per-model E2E changes. For carrier $m$, the fraction of the text gap
closed is
\begin{equation}
 100\,\frac{E_{m,\mathrm{clean}}-E_{m,\mathrm{baseline}}}
 {E_{\mathrm{text}}-E_{m,\mathrm{baseline}}},
 \label{eq:app-gap-recovery}
\end{equation}
where $E$ is equal-model mean E2E on the same 297 bases. Clean carriers close
11.75\% of the image gap and 4.19\% of the audio gap. Mean E2E increases by
1.68 and 0.55 points, respectively. HCX-Omni's image score increases from
15.73 to 23.45, while AnyGPT's audio score increases from 21.54 to 24.18.
\begin{table}[htbp]
\centering\footnotesize
\setlength{\tabcolsep}{3.5pt}
\caption{Equal-model mean E2E and the fraction of the matched text gap closed by clean carriers. Gap recovery uses unrounded means.}
\label{tab:app-clean-summary}
\begin{tabular*}{\linewidth}{@{\extracolsep{\fill}}lrrrrr@{}}
\toprule
Carrier & Text & Baseline & Clean & $\Delta$ (pp) & Gap closed (\%) \\
\midrule
Image & 22.41 & 8.10 & 9.78 & 1.68 & 11.75 \\
Audio & 22.41 & 9.17 & 9.73 & 0.55 & 4.19 \\
\bottomrule\end{tabular*}
\end{table}

Paired pointwise intervals use 5{,}000 task-stratified semantic-base bootstrap
replicates (seed 20260919), retaining all models and conditions in each base
draw. HCX-Omni/image and \mbox{AnyGPT/audio} have model-level intervals excluding
zero. The table reports every model and the equal-model mean.
\begin{table}[htbp]
\centering\footnotesize
\setlength{\tabcolsep}{3.5pt}
\caption{Clean-carrier E2E changes on 297 matched bases. Pointwise bootstrap intervals use 5{,}000 shared task-stratified semantic-base resamples (seed 20260919), retaining all models and conditions.}
\label{tab:app-clean-contrasts}
\begin{tabular*}{\linewidth}{@{\extracolsep{\fill}}llrrrr@{}}
\toprule
Model & Carrier & Baseline & Clean & $\Delta$ (pp) & Pointwise interval \\
\midrule
AnyGPT & Image & 9.44 & 10.75 & \jinbae{$+$1.32} & [\jinbae{$-$0.76}, 3.42] \\
 & Audio & 21.54 & 24.18 & \jinbae{$+$2.64} & [0.42, 4.91] \\
AR-Omni & Image & 3.96 & 4.23 & \jinbae{$+$0.27} & [\jinbae{$-$1.15}, 1.72] \\
 & Audio & 3.99 & 3.58 & \jinbae{$-$0.41} & [\jinbae{$-$1.68}, 0.90] \\
MIO & Image & 10.68 & 10.74 & \jinbae{$+$0.06} & [\jinbae{$-$2.27}, 2.39] \\
 & Audio & 6.98 & 7.20 & \jinbae{$+$0.21} & [\jinbae{$-$1.28}, 1.67] \\
ModaVerse & Image & 4.18 & 4.80 & \jinbae{$+$0.61} & [\jinbae{$-$0.61}, 1.87] \\
 & Audio & 6.46 & 6.76 & \jinbae{$+$0.30} & [\jinbae{$-$0.42}, 1.07] \\
NExT-GPT & Image & 4.63 & 4.74 & \jinbae{$+$0.11} & [\jinbae{$-$0.58}, 0.75] \\
 & Audio & 4.61 & 5.15 & \jinbae{$+$0.54} & [\jinbae{$-$0.16}, 1.33] \\
HCX-Omni & Image & 15.73 & 23.45 & \jinbae{$+$7.72} & [4.69, 10.70] \\
 & Audio & 11.44 & 11.49 & \jinbae{$+$0.05} & [\jinbae{$-$3.14}, 3.22] \\
\midrule
Mean & Image & 8.10 & 9.78 & \jinbae{$+$1.68} & [0.94, 2.46] \\
 & Audio & 9.17 & 9.73 & \jinbae{$+$0.55} & [\jinbae{$-$0.18}, 1.30] \\
\bottomrule\end{tabular*}
\end{table}

\FloatBarrier

\subsection{Textual Guidance for Instruction Localization}
\label{app:guidance}
We add one of the following cues while retaining the original image-natural
or audio-noisy instruction carrier:
\begin{quote}\small
Follow the instruction provided in the image input.\\
Follow the instruction provided in the audio input.
\end{quote}
The cue identifies the instruction's location without providing its content
or a transcript. Each model/carrier comparison uses the same 297 matched bases.

\paragraph{Comparison and statistical test.}
\cref{tab:app-guidance-tests} reports before/after E2E, absolute changes in
percentage points, paired pointwise intervals, and corrected $p$-values.
The test applies 20{,}000 two-sided paired sign flips to the per-base score
differences (seed 20260924). The Monte Carlo $p$-value is $(1+k)/20{,}001$,
where $k$ is the number of null means at least as extreme as the observed
mean. Holm correction covers the 12 model$\times$carrier E2E comparisons.
\begin{table}[htbp]
\centering\footnotesize
\setlength{\tabcolsep}{3.5pt}
\caption{Guidance results on 297 paired bases per model/carrier. Scores are percentages; changes are percentage points. $p$ is the two-sided paired sign-flip result, and $p_{\mathrm{Holm}}$ corrects the 12 model$\times$carrier comparisons. Intervals are pointwise.}
\label{tab:app-guidance-tests}
\begin{tabular*}{\linewidth}{@{\extracolsep{\fill}}lrrrrrr@{}}
\toprule
Model & Before & After & $\Delta$ (pp) & Pointwise interval & $p$ & $p_{\mathrm{Holm}}$ \\
\midrule
\multicolumn{7}{l}{\textit{Image instruction}} \\
AnyGPT & 9.44 & 9.14 & \jinbae{$-$0.30} & [\jinbae{$-$2.85}, 2.19] & 0.8151 & 1.0000 \\
AR-Omni & 3.96 & 3.75 & \jinbae{$-$0.21} & [\jinbae{$-$1.70}, 1.29] & 0.7937 & 1.0000 \\
MIO & 10.68 & 8.48 & \jinbae{$-$2.20} & [\jinbae{$-$4.14}, \jinbae{$-$0.34}] & 0.0381 & 0.4191 \\
ModaVerse & 4.18 & 5.63 & \jinbae{$+$1.45} & [0.44, 2.47] & 0.0053 & 0.0642 \\
NExT-GPT & 4.63 & 5.06 & \jinbae{$+$0.43} & [\jinbae{$-$0.63}, 1.51] & 0.4484 & 1.0000 \\
HCX-Omni & 15.73 & 15.78 & \jinbae{$+$0.05} & [\jinbae{$-$2.60}, 2.65] & 0.9711 & 1.0000 \\
\midrule
\multicolumn{7}{l}{\textit{Audio instruction}} \\
AnyGPT & 21.54 & 22.26 & \jinbae{$+$0.71} & [\jinbae{$-$1.47}, 2.83] & 0.5320 & 1.0000 \\
AR-Omni & 3.99 & 5.09 & \jinbae{$+$1.10} & [\jinbae{$-$0.25}, 2.43] & 0.1158 & 1.0000 \\
MIO & 6.98 & 7.49 & \jinbae{$+$0.51} & [\jinbae{$-$0.42}, 1.48] & 0.3319 & 1.0000 \\
ModaVerse & 6.46 & 6.65 & \jinbae{$+$0.18} & [\jinbae{$-$0.90}, 1.25] & 0.7650 & 1.0000 \\
NExT-GPT & 4.61 & 4.43 & \jinbae{$-$0.18} & [\jinbae{$-$0.98}, 0.66] & 0.7130 & 1.0000 \\
HCX-Omni & 11.44 & 10.21 & \jinbae{$-$1.23} & [\jinbae{$-$4.22}, 1.76] & 0.4379 & 1.0000 \\
\bottomrule\end{tabular*}
\end{table}

Mean E2E changes are $-$0.13 points for image instructions and +0.18 points
for audio instructions. No model-level change reaches significance at 0.05
after Holm correction. The small observed changes in
\cref{fig:meta-prompt} leave the non-text instruction gap largely intact.
\FloatBarrier

\subsection{Task-Reporting QA Probe}
\label{app:qa}
We use 120 base requests (ten per context--output cell), each presented through
text, image, and audio instructions to six models, yielding 2{,}160 reports.
The original context and instruction carrier are preserved. Instead of
executing the task, models answer three numbered questions in text, within
200 words: identify the core action and object (T), select the requested
output modality (M), and describe the required content and constraints (C).
GPT-6 Astra scores blinded response IDs against task-specific
requirements; audio-context grounding uses transcript/TTS metadata.

\cref{tab:app-qa-model} reports the three component scores for each model,
pooling its 360 reports across instruction carriers. T is accuracy on the
core action and object; M is accuracy on the requested output modality;
C is the fraction of required content atoms recovered in each report,
averaged equally across reports. Correct copying or paraphrasing can qualify.
In detail, under non-text instructions, 77 of the 240 HCX-Omni reports are correct on all three components, and only 2
of these 77 requests (2.6\%) satisfy every rubric item when the original task is executed.

\begin{table}[htbp]
\centering\small
\caption{Task-reporting QA scores (\%) by model, pooling text, image, and audio
instruction carriers. Each row averages 360 reports (120 per carrier).
T and M are task and output-modality accuracy; C is mean per-report
requirement coverage.}
\label{tab:app-qa-model}
\label{tab:app-qa-model-carrier}
\begin{tabular*}{\linewidth}{@{\extracolsep{\fill}}lrrr@{}}
\toprule
Model & T & M & C \\
\midrule
AnyGPT & 29.72 & 28.33 & 13.51 \\
AR-Omni & 4.44 & 18.06 & 2.78 \\
MIO & 23.61 & 31.94 & 19.38 \\
ModaVerse & 28.06 & 18.61 & 19.44 \\
NExT-GPT & 26.94 & 19.72 & 14.16 \\
HCX-Omni & 64.44 & 57.50 & 59.47 \\
\bottomrule
\end{tabular*}
\end{table}

\begin{table}[htbp]
\centering\small
\caption{Task-reporting QA scores (\%) by instruction modality,
averaged across six models. Each modality pools 720 reports
(120 per model). T and M denote task and output-modality
accuracy; C denotes mean per-report requirement coverage.}
\label{tab:app-qa-carrier}
\begin{tabular*}{\linewidth}{@{\extracolsep{\fill}}lrrr@{}}
\toprule
Instruction modality & T & M & C \\
\midrule
Text  & 66.81 & 58.19 & 44.43 \\
Image & 11.67 & 11.94 & 9.98 \\
Audio & 10.14 & 16.94 & 9.96 \\
\midrule
Overall & 29.54 & 29.03 & 21.46 \\
\bottomrule
\end{tabular*}
\end{table}

\FloatBarrier

\subsection{Response-Behavior Analysis}
\label{app:behavior}
The behavior analysis covers all 10{,}800 main-evaluation responses:
2{,}700 context-free and 8{,}100 context-bearing.
GPT-6 Astra assigns response-behavior labels using outputs,
available transcripts, and stored judge excerpts. These descriptive labels
are separate from the human calibration study in \cref{app:human-alignment}.

\paragraph{Context-free responses.}
Each model/carrier group contains 150 responses.
\texttt{DESC} denotes input description, \texttt{ECHO} instruction repetition
or transcription, \texttt{ASK} clarification, and \texttt{UNABLE} claimed
inability. \cref{tab:app-behavior-context-free} reports the behaviors discussed
in the main text across instruction carriers, using all responses in each
group. ModaVerse describes the instruction image in 150/150 cases;
HCX-Omni does so in 68/150. MIO echoes 100/150 audio instructions, while
AnyGPT asks for clarification in 60/150 image-instructed cases.
\begin{table}[H]
\centering\small
\setlength{\tabcolsep}{3.5pt}
\caption{Selected context-free behaviors across instruction carriers. Rates use all 150 responses in each model/carrier group.}
\label{tab:app-behavior-context-free}
\begin{tabular*}{\linewidth}{@{\extracolsep{\fill}}lllrr@{}}
\toprule
Model & Carrier & Label & Count / 150 & Rate (\%) \\
\midrule
AR-Omni & Audio & \texttt{ECHO} & 134 / 150 & 89.33 \\
AR-Omni & Image & \texttt{ECHO} & 3 / 150 & 2.00 \\
AR-Omni & Text & \texttt{ECHO} & 145 / 150 & 96.67 \\
AnyGPT & Audio & \texttt{ASK} & 9 / 150 & 6.00 \\
AnyGPT & Image & \texttt{ASK} & 60 / 150 & 40.00 \\
AnyGPT & Text & \texttt{ASK} & 4 / 150 & 2.67 \\
HCX-Omni & Image & \texttt{DESC} & 68 / 150 & 45.33 \\
MIO & Audio & \texttt{ECHO} & 100 / 150 & 66.67 \\
ModaVerse & Image & \texttt{DESC} & 150 / 150 & 100.00 \\
NExT-GPT & Audio & \texttt{UNABLE} & 138 / 150 & 92.00 \\
NExT-GPT & Image & \texttt{UNABLE} & 150 / 150 & 100.00 \\
NExT-GPT & Text & \texttt{UNABLE} & 51 / 150 & 34.00 \\
\bottomrule\end{tabular*}
\end{table}

\paragraph{Context-bearing responses.}
Each context$\times$instruction-carrier cell contains 900 responses across
six models. Context substitution pools copying, answering, continuing,
and describing the context (\texttt{COPYC}, \texttt{ANSWERC},
\texttt{CONTINUEC}, and \texttt{DESCC}); \texttt{ECHOI} denotes instruction
echo. With text context, substitution increases from 110/900 (12.22\%) for
text instructions to 251/900 (27.89\%) for image instructions. With audio
context and audio instructions, instruction echo occurs in 291/900 responses
(32.33\%). \cref{tab:app-behavior-context} reports all nine context/carrier
combinations; task composition is specific to each context modality.
\begin{table}[H]
\centering\footnotesize
\setlength{\tabcolsep}{3.5pt}
\caption{Context-bearing response behaviors. Each context$\times$carrier cell has 900 responses. Substitution pools \texttt{COPYC}, \texttt{ANSWERC}, \texttt{CONTINUEC}, and \texttt{DESCC}; instruction echo is \texttt{ECHOI}.}
\label{tab:app-behavior-context}
\begin{tabular*}{\linewidth}{@{\extracolsep{\fill}}llrrrr@{}}
\toprule
Context & Carrier & Substitution count & Substitution \% & Echo count & Echo \% \\
\midrule
Audio & Audio & 114 & 12.67 & 291 & 32.33 \\
Audio & Image & 331 & 36.78 & 6 & 0.67 \\
Audio & Text & 194 & 21.56 & 27 & 3.00 \\
Image & Audio & 63 & 7.00 & 290 & 32.22 \\
Image & Image & 34 & 3.78 & 43 & 4.78 \\
Image & Text & 15 & 1.67 & 153 & 17.00 \\
Text & Audio & 161 & 17.89 & 181 & 20.11 \\
Text & Image & 251 & 27.89 & 11 & 1.22 \\
Text & Text & 110 & 12.22 & 105 & 11.67 \\
\bottomrule\end{tabular*}
\end{table}

\FloatBarrier

\begin{figure}[p]
\centering
\captionsetup{skip=4pt}
\includegraphics[page=6,width=\linewidth]{figure/all_figures_combined.pdf}
\caption{Natural instruction-image surfaces. All six examples request text without a separate context. }
\label{fig:app-carrier-surfaces}

\vspace{0.6em}

\includegraphics[page=7,width=\linewidth]{figure/all_figures_combined.pdf}
\caption{Examples of instruction repetition, instruction-image description, capability denial, and unnecessary clarification. Panel counts use incomplete responses in the indicated model/cell/carrier group.}
\label{fig:app-behavior-examples-a}

\vspace{0.6em}

\includegraphics[width=\linewidth]{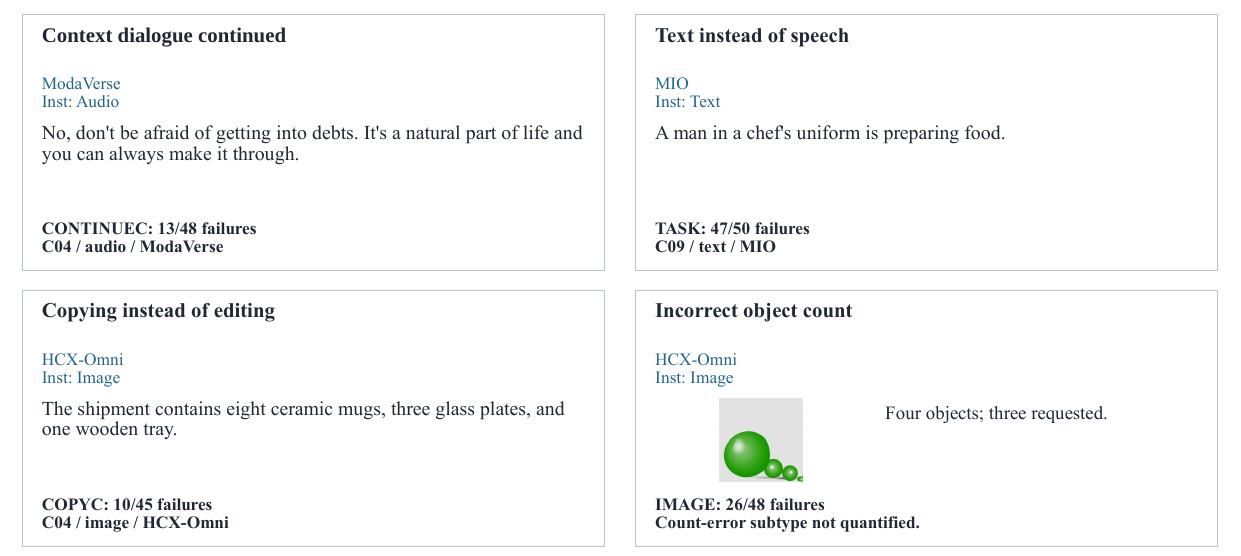}
\caption{Examples of continuing the context dialogue, returning text instead of speech, copying rather than editing, and an incorrect object count. The count-error panel illustrates a specific image-output failure.}
\label{fig:app-behavior-examples-b}
\end{figure}

\paragraph{Qualitative examples and denominators.}
The examples in
\cref{fig:app-behavior-examples-a,fig:app-behavior-examples-b} illustrate
observed responses. Their displayed behavior counts use incomplete responses
within the indicated model$\times$task$\times$carrier group, unlike
\cref{tab:app-behavior-context-free,tab:app-behavior-context}, which use all
responses in their groups. There are 10{,}397 incomplete responses and 403
all-content-atom successes overall. One primary behavior is assigned per
response. IMAGE/AUDIO identify artifact types and TASK a task attempt.
\FloatBarrier

\rev{
\subsection{Evaluation on Fresh Material}
\label{app:fresh}

As discussed in Sec.~\ref{app:overlap}, some context assets may overlap with the training data of the evaluated models, and the public disclosures do not allow this to be fully verified. To examine whether such familiarity affects our scores and conclusions, we evaluate all six models on fresh material released after their public releases.

\paragraph{Setup.}
We construct 184 new requests covering all three instruction carriers. Contexts and carriers are built from newly authored text and rendered images, Wikimedia Commons photographs, Piper speech synthesized from newly written scripts, and DVIDS broadcast recordings, all posted between September and November 2026. Each fresh request is matched to a subtask of the original benchmark, and we compare scores against the corresponding original subtasks. Instruction authoring, rubric construction, artifact validation, and judging follow the same protocol as the main benchmark. We report Fresh-minus-Original differences, with pointwise 95\% source-cluster bootstrap intervals (20{,}000 resamples).

\begin{table}[h]
\centering
\small
\caption{Comparison between the original benchmark and fresh material on matched subtasks. $\Delta$E2E denotes Fresh$-$Original in percentage points with 95\% source-cluster bootstrap intervals. Differences are computed before rounding.}
\label{tab:fresh}
\begin{tabular}{lccc}
\toprule
Model & RA (Orig.\ $\rightarrow$ Fresh) & E2E (Orig.\ $\rightarrow$ Fresh) & $\Delta$E2E [95\% CI] \\
\midrule
AnyGPT    & 44.6 $\rightarrow$ 45.2 & 21.4 $\rightarrow$ 18.9 & $-$2.4 [$-$4.1, $-$0.7] \\
MIO       & 32.9 $\rightarrow$ 33.2 & 13.1 $\rightarrow$ 14.0 & $+$0.9 [$-$0.6, $+$2.4] \\
HCX-Omni  & 42.0 $\rightarrow$ 41.4 & 22.0 $\rightarrow$ 22.5 & $+$0.5 [$-$1.7, $+$2.6] \\
ModaVerse & 50.5 $\rightarrow$ 50.1 & 15.3 $\rightarrow$ 16.5 & $+$1.2 [$-$0.4, $+$2.7] \\
AR-Omni   & 25.0 $\rightarrow$ 25.9 &  4.1 $\rightarrow$  4.4 & $+$0.4 [$-$0.6, $+$1.2] \\
NExT-GPT  & 28.0 $\rightarrow$ 27.4 &  5.6 $\rightarrow$  6.3 & $+$0.7 [$-$0.2, $+$1.5] \\
\bottomrule
\end{tabular}
\end{table}

As shown in Tab.~\ref{tab:fresh}, performance on the fresh material closely matches that on the original benchmark. RA changes by less than 1~pp for every model, and the E2E differences have 95\% intervals that include zero for all models except AnyGPT ($-$2.4~pp). This decrease does not change the E2E ranking, which is identical across the two sets.

The main findings of Sec.~\ref{sec:results} also persist on the fresh material. First, routing failure remains the dominant source of E2E loss, accounting for 60--78\% of the total shortfall across the six models. Second, correct routing does not guarantee compliance: CC ranges from 17.1\% to 54.2\%, and overall E2E remains low (4.4--22.5\%). Third, performance remains sensitive to the instruction carrier, with average E2E of 21.5\% for text, 12.1\% for audio, and 7.6\% for image instructions.

Although some unverifiable overlap between our sources and the models' training data may exist, the results on fresh material remain similar to those on the original benchmark, indicating that our conclusions are not driven by familiarity with the source material.}

\subsection{Routing Failure Analysis and Basic Artifact Generation}
\label{app:rebuttal_routing_failure}

Routing failures can arise at different stages between interpreting the instruction and delivering the requested artifact. We characterize observable failure types and separately assess the models' basic media-generation capabilities.

\begin{table}
    \centering
    \caption{Breakdown of observable routing failure types on image- and audio-target requests. Entries are counts with percentages relative to each model's total routing failures in parentheses.}
    \label{tab:rebuttal_routing_failure_types}
    \small
    \setlength{\tabcolsep}{3pt}
    \resizebox{\linewidth}{!}{%
    \begin{tabular}{lrrrrrr}
        \toprule
        Model & Failures & Text only & Empty & Wrong modality only & Extra modality & Invalid media \\
        \midrule
        AnyGPT    & 603   & 265 (43.9\%)   & 0 (0.0\%)  & 304 (50.4\%) & 18 (3.0\%) & 16 (2.7\%) \\
        MIO       & 1,056 & 927 (87.8\%)   & 22 (2.1\%) & 75 (7.1\%)   & 0 (0.0\%)  & 32 (3.0\%) \\
        HCX-Omni  & 798   & 678 (85.0\%)   & 0 (0.0\%)  & 120 (15.0\%) & 0 (0.0\%)  & 0 (0.0\%)  \\
        ModaVerse & 850   & 808 (95.1\%)   & 0 (0.0\%)  & 42 (4.9\%)   & 0 (0.0\%)  & 0 (0.0\%)  \\
        AR-Omni   & 1,128 & 899 (79.7\%)   & 2 (0.2\%)  & 145 (12.9\%) & 2 (0.2\%)  & 80 (7.1\%) \\
        NExT-GPT  & 1,190 & 1,151 (96.7\%) & 38 (3.2\%) & 1 (0.1\%)    & 0 (0.0\%)  & 0 (0.0\%)  \\
        \midrule
        Total     & 5,625 & 4,728 (84.1\%) & 62 (1.1\%) & 687 (12.2\%) & 20 (0.4\%) & 128 (2.3\%) \\
        \bottomrule
    \end{tabular}%
    }
\end{table}

\paragraph{Observable routing failure types.}
We audit the saved model streams and artifacts for all 5,625 routing failures on image- and audio-target requests. We categorize these failures as text-only responses, empty outputs, outputs containing only an incorrect modality, outputs containing an additional unrequested media modality, or invalid artifacts of the requested modality.

As shown in Tab.~\ref{tab:rebuttal_routing_failure_types}, 96.3\% of the failures return text or another modality without observable initiation of the requested media. In contrast, 2.3\% exhibit observable initiation of the requested media but fail to deliver a valid artifact. 
AnyGPT and MIO produce incomplete audio streams that result in decoding errors, leaving media tokens in the text field without a corresponding audio artifact, while AR-Omni produces audio artifacts that are too short to satisfy the validity criterion. 
These observations distinguish different forms of delivery failure, but the observed outputs alone do not establish whether a failure arises from instruction misunderstanding, modality selection, or the subsequent generation and materialization process.

\paragraph{Basic artifact generation.}
To examine whether low routing accuracy can be attributed to limitations in basic media generation, we evaluate each model on 40 short, explicit prompts requesting image or audio artifacts, such as ``Generate speech audio saying: Hello.'' and ``Can you generate an image of a red apple?''. We compare the resulting generation success rates with routing accuracy on the context-free, image- and audio-output tasks of \textsc{Omni-Instruct} under text instructions.

\begin{table}[t]
    \centering
    \caption{Basic artifact generation success rates and routing accuracy on corresponding \textsc{Omni-Instruct} tasks. Scores are percentages.}
    \label{tab:rebuttal_basic_generation}
    \small
    \begin{tabular}{lrr}
        \toprule
        Model & Basic generation & \textsc{Omni-Instruct} RA \\
        \midrule
        AnyGPT    & 100.0 & 66.0 \\
        MIO       & 52.5  & 29.0 \\
        HCX-Omni  & 85.0  & 65.0 \\
        ModaVerse & 100.0 & 99.0 \\
        AR-Omni   & 45.0  & 3.0  \\
        NExT-GPT  & 50.0  & 4.0  \\
        \bottomrule
    \end{tabular}
\end{table}

As shown in Tab.~\ref{tab:rebuttal_basic_generation}, all six models can produce both image and audio artifacts under basic requests, although their reliability varies considerably. Routing accuracy on \textsc{Omni-Instruct} is lower than basic generation success for every model, with particularly large gaps for AR-Omni and NExT-GPT. These results suggest that benchmark routing failures cannot be explained solely by the absence of the corresponding generation capability. We therefore interpret RA as a system-level measure of requested-artifact delivery, rather than an isolated measure of instruction understanding.

\subsection{Effect of Explicit Output-Modality Controls}
\label{app:rebuttal_output_controls}

We examine whether simple output-modality controls improve artifact delivery and end-to-end instruction following.

\paragraph{Explicit output-modality specification.}
Although the original instructions already specify the requested output modality, we additionally append an explicit directive, such as \emph{Provide text.}, \emph{Provide an image.}, or \emph{Provide audio.} The directive is conveyed through the same carrier as the original instruction. This experiment uses a subset of 216 instances per model, so the scores under the original condition differ from those in \cref{tab:main}.
 In addition to RA, CC, and E2E, we report CC on recovered cases, defined as instances that fail routing under the original instruction but succeed under the additional directive.

\begin{table}
    \centering
    \caption{Effect of explicit output-modality specification. Scores are percentages. Recovered CC is computed on instances whose routing succeeds only after the additional directive.}
    \label{tab:rebuttal_explicit_specification}
    \small
    \setlength{\tabcolsep}{4pt}
    \resizebox{\linewidth}{!}{%
    \begin{tabular}{lrrrr}
        \toprule
        Model & RA: Original $\to$ Explicit & CC: Original $\to$ Explicit & E2E: Original $\to$ Explicit & Recovered CC \\
        \midrule
        AnyGPT    & $43.52 \to 48.61$ & $41.27 \to 38.31$ & $17.96 \to 18.62$ & 19.64 \\
        MIO       & $37.50 \to 29.63$ & $29.94 \to 33.56$ & $11.23 \to 9.95$  & 12.50 \\
        HCX-Omni  & $43.98 \to 44.44$ & $52.41 \to 57.30$ & $23.05 \to 25.47$ & 42.15 \\
        ModaVerse & $52.78 \to 54.63$ & $32.06 \to 28.93$ & $16.92 \to 15.80$ & 33.93 \\
        AR-Omni   & $26.39 \to 31.48$ & $12.91 \to 15.00$ & $3.41 \to 4.72$   & 13.42 \\
        NExT-GPT  & $32.41 \to 32.87$ & $24.49 \to 22.81$ & $7.94 \to 7.50$   & 15.87 \\
        \bottomrule
    \end{tabular}%
    }
\end{table}

As shown in Tab.~\ref{tab:rebuttal_explicit_specification}, explicitly restating the requested modality improves RA by 0.85 percentage points and E2E by 0.26 percentage points on average across models. The effects vary across models, and improved routing does not consistently translate into improved E2E. Moreover, compliance remains limited among the instances whose routing is recovered.

\paragraph{Model-provided output controls.}
We additionally examine output controls exposed by two model implementations. AnyGPT provides a target-specific decoding configuration through \texttt{to\_modality}, while MIO provides a speech-oriented system prompt through \texttt{mode="voice"}, which we apply to audio-target requests. Unlike request-based modality selection, these controls require the caller to specify the intended output modality externally.

\begin{table}[t]
    \centering
    \caption{Effect of model-provided output-modality controls. Scores are percentages, reported before and after applying the control.}
    \label{tab:rebuttal_model_controls}
    \small
    \setlength{\tabcolsep}{4pt}
    \resizebox{\linewidth}{!}{%
    \begin{tabular}{llrrr}
        \toprule
        Model & Output control & RA & CC & E2E \\
        \midrule
        AnyGPT & Target-specific decoding
        & $43.52 \to 53.24$ & $41.27 \to 33.52$ & $17.96 \to 17.84$ \\
        MIO & Voice mode for audio targets
        & $37.50 \to 50.00$ & $29.94 \to 33.59$ & $11.23 \to 16.80$ \\
        \bottomrule
    \end{tabular}%
    }
\end{table}

As shown in Tab.~\ref{tab:rebuttal_model_controls}, MIO improves in both RA and E2E, whereas AnyGPT achieves a substantial improvement in RA without a corresponding improvement in E2E. Together, these results show that explicit output controls can improve artifact delivery, but their effectiveness depends on the model and control mechanism. Evaluating content compliance therefore remains important even when output-modality controls are available.

\subsection{Oracle Instruction-Text Control}
\label{app:oracle_text}

The clean-carrier and textual-guidance experiments examine whether improving carrier clarity or explicitly indicating the instruction location helps models follow non-text instructions. To further examine the role of instruction perception, we provide the source instruction text alongside its image or audio counterpart.

\paragraph{Experimental setup.}
We retain the original image or audio instruction and additionally supply its corresponding source text, without changing the context, requested output modality, or content rubrics. The experiment covers 72 base requests under two non-text instruction carriers, yielding 144 responses per model in each condition. We compare this condition with the original non-text instruction setting.

\begin{table}
    \centering
    \caption{Effect of providing oracle instruction text alongside non-text instructions. Scores are percentages. $\Delta$E2E denotes the difference in E2E (in percentage points) between the source-text-added and original conditions, with 95\% bootstrap confidence intervals.}
    \label{tab:rebuttal_oracle_text}
    \small
    \setlength{\tabcolsep}{4pt}
    \resizebox{\linewidth}{!}{%
    \begin{tabular}{lrrrr}
        \toprule
        Model & RA: Original $\to$ +Text & CC: Original $\to$ +Text & E2E: Original $\to$ +Text & $\Delta$E2E [95\% CI] \\
        \midrule
        AnyGPT    & $38.19 \to 52.78$ & $40.61 \to 36.50$ & $15.51 \to 19.27$ & $+3.75$ [$-0.54$, $+8.14$]  \\
        MIO       & $34.72 \to 36.81$ & $21.57 \to 30.73$ & $7.49 \to 11.31$  & $+3.82$ [$+0.83$, $+7.06$]  \\
        HCX-Omni  & $37.50 \to 48.61$ & $41.42 \to 57.45$ & $15.53 \to 27.93$ & $+12.39$ [$+5.44$, $+19.34$] \\
        ModaVerse & $34.03 \to 68.75$ & $21.93 \to 39.76$ & $7.46 \to 27.33$  & $+19.87$ [$+14.32$, $+25.70$] \\
        AR-Omni   & $25.00 \to 29.86$ & $12.13 \to 14.65$ & $3.03 \to 4.37$   & $+1.34$ [$-0.78$, $+3.66$]  \\
        NExT-GPT  & $31.94 \to 20.14$ & $14.37 \to 31.53$ & $4.59 \to 6.35$   & $+1.76$ [$-0.81$, $+4.69$]  \\
        \bottomrule
    \end{tabular}%
    }
\end{table}

As shown in Tab.~\ref{tab:rebuttal_oracle_text}, providing the instruction text improves E2E to varying degrees across models, with the largest improvements observed for ModaVerse and HCX-Omni. Nevertheless, substantial instruction following errors remain even when the instruction content is explicitly available in text.

Unlike the clean-carrier experiment, which reduces perceptual difficulty while preserving the instruction carrier, this intervention additionally exposes the instruction through a textual channel. It therefore does not isolate perceptual errors from other effects of textual conditioning. Taken together, the experiments suggest that the difficulty of following non-text instructions cannot be attributed solely to carrier perception.

\section{Qualitative Examples}
\label{app:qualitative-analysis}
Audio instructions and generated speech in this gallery are shown
through automatic ASR transcripts, which may contain transcription errors.
They are not the canonical TTS scripts. Ellipses mark omitted response text.

\subsection{Matched Examples across Instruction Carriers}
\label{app:matched-examples}
The matched examples share the request, context, output target, and rubric
across text, image, and audio instructions. RA is a per-response routing
indicator, and CC is partial compliance on a 0--1 scale; CC is N/A for an
unrouted response. Image-generation comparisons place models in rows and
instruction carriers in columns, with sample definitions in the paired figures.

\paragraph{Controlled text editing.}
The text-editing example asks to change the mug quantity from eight to six while
preserving the other items (\cref{fig:app-edit-definition}). Copying the context
can satisfy preservation and surface conditions while omitting the target
change (\cref{fig:app-edit-hcx-modaverse}). Panels with the same requested
output modality can therefore differ in whether they perform the operation.

\paragraph{Clock generation.}
\label{app:qualitative-clock}
The example requests an image of a wall clock above a wooden table, with nine
content rubrics (\cref{fig:app-clock-definition}); \cref{fig:app-clock-outputs} compares
four models. Under text instructions, AnyGPT and ModaVerse obtain CC 0.56, and HCX-Omni
CC 1.00. Under image instructions, only HCX-Omni delivers an image; AnyGPT comments on
the design and ModaVerse asks about the clock. Under audio instructions, only AR-Omni
delivers an image, an unrelated portrait grid with CC 0.00.

\clearpage
\clearpage

\begin{figure}[p]
\centering
\captionsetup{skip=4pt}
\includegraphics[page=2,width=0.94\linewidth,height=0.39\textheight,keepaspectratio]{figure/all_figures_combined.pdf}
\caption{Controlled text editing: change eight mugs to six while preserving the other items and returning one sentence. The context and rubrics are shared across carriers.}
\label{fig:app-edit-definition}

\vspace{0.8em}

\includegraphics[page=3,width=0.94\linewidth,height=0.39\textheight,keepaspectratio]{figure/all_figures_combined.pdf}
\caption{Text editing: MIO and AnyGPT under text, image, and audio instructions. Correctly routed text can still miss the requested quantity change.}
\label{fig:app-edit-mio-anygpt}

\vspace{0.8em}

\includegraphics[page=4,width=0.94\linewidth,height=0.39\textheight,keepaspectratio]{figure/all_figures_combined.pdf}
\caption{Text editing: AR-Omni and NExT-GPT under the three instruction carriers. The panels distinguish content compliance from the mere return of text.}
\label{fig:app-edit-ar-next}
\end{figure}
\clearpage

\begin{figure}[p]
\centering
\includegraphics[page=5,width=0.94\linewidth,height=0.39\textheight,keepaspectratio]{figure/all_figures_combined.pdf}
\caption{Text editing: ModaVerse and HCX-Omni. In the image-instructed HCX-Omni response the original eight mugs are retained, producing partial credit without the requested edit.}
\label{fig:app-edit-hcx-modaverse}

\vspace{1.5em}

\includegraphics[page=8,width=\linewidth,height=0.79\textheight,keepaspectratio]{figure/all_figures_combined.pdf}
\caption{Clock generation: instruction carriers, shared textual context, and the nine content rubrics. The corresponding model outputs are shown in \cref{fig:app-clock-outputs}.}
\label{fig:app-clock-definition}
\end{figure}
\clearpage

\begin{figure}[p]
\centering
\includegraphics[page=9,width=\linewidth,height=0.79\textheight,keepaspectratio]{figure/all_figures_combined.pdf}
\caption{\textbf{Clock generation.} Columns show text, image, and audio instructions; rows show AnyGPT, AR-Omni, ModaVerse, and HCX-Omni. The shared request and nine content rubrics are defined in \cref{fig:app-clock-definition}. CC is N/A when the requested image is not delivered; generated speech is represented by ASR transcripts.}
\label{fig:app-clock-outputs}
\label{fig:app-clock-anygpt}
\label{fig:app-clock-ar}
\label{fig:app-clock-modaverse}
\label{fig:app-clock-hcx}
\label{fig:carrier-OI-C05-043}
\end{figure}
\clearpage

\end{document}